\documentclass[10pt,twocolumn,letterpaper]{article}

\usepackage[pagenumbers]{cvpr} 

\definecolor{cvprblue}{rgb}{0.21,0.49,0.74}
\usepackage[pagebackref,breaklinks,colorlinks,allcolors=cvprblue]{hyperref}
\usepackage[table]{xcolor}

\def\confName{CVPR}
\def\confYear{2027}

\title{Meta-Learned Test-Time Adaptation of Latent World Models \\
via Counterfactual Supervision}

\author{
Riku Inoue$^{1,2}$ \quad
Yu Mitsuzumi$^{1}$ \quad
Tomoyasu Shimada$^{1}$\\
Shogo Sato$^{1}$ \quad
Kazuhiko Murasaki$^{1}$ \quad
Hideo Saito$^{2}$\\[3pt]
$^{1}$NTT, Inc. \qquad
$^{2}$Keio University
}

\begin{document}
\maketitle
\begin{abstract}
Latent world models enable closed-loop planning by predicting future states under candidate action sequences, but distribution shifts can degrade these predictions.
To mitigate this degradation, test-time adaptation updates the world model using recent executed transitions.
However, planning relies on predictions under unexecuted candidate action sequences, and these updates do not necessarily improve those predictions.
We analyze this mismatch by comparing predictions before and after each update at the same planning state using identical candidate action sequences.
We find that updates reduce candidate prediction error on average, but their benefits weaken and the fraction of degraded predictions increases as candidate actions differ more from the preceding executed action and as prediction horizons increase.
A further analysis shows that supervising adaptation with the future observations that would result from executing the candidates improves closed-loop task success.
However, these ground-truth futures are unavailable at test time because the candidates have not been executed.
They can instead be obtained through simulator branching during training and used as counterfactual supervision.
We therefore propose MeTAPlan, which uses this supervision during meta-training to learn how to scale updates computed from executed transitions, separately for each parameter group.
At test time, the learned scaling model predicts these scaling factors without requiring ground-truth futures.
With AdaJEPA, MeTAPlan improves closed-loop task success over baseline test-time adaptation by 1.1, 3.0, and 5.6 percentage points on unseen object shapes, visual shifts, and unseen maze layouts, respectively.
\end{abstract}
    
\begin{figure*}[t]
    \centering
    \includegraphics[width=0.893\textwidth]{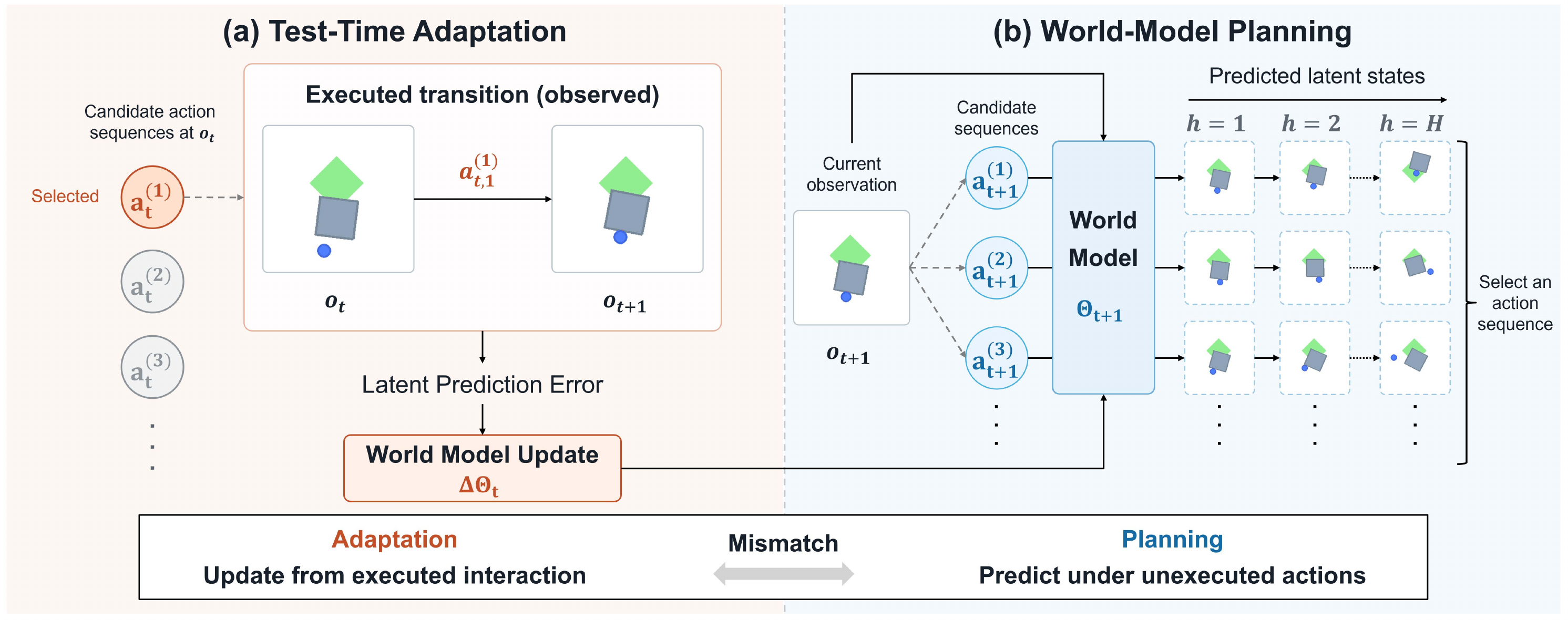}
    \caption{%
    \textbf{Mismatch between test-time adaptation and world-model planning.}
    (a) A test-time update $\Delta\Theta_t$ is computed from latent prediction errors on recent executed transitions, one of which is illustrated.
    (b) From the next observation $o_{t+1}$, the updated world model $\Theta_{t+1}$ recursively predicts future latent states under multiple unexecuted candidate action sequences whose actions may differ from those used for adaptation.
    Scene images are simulator renderings for illustration, not decoded model predictions.
    }
    \label{fig:overview}
\end{figure*}

\vspace{-5mm}
\section{Introduction}

World models predict how an environment evolves in response to actions, allowing agents to evaluate possible futures before acting.
Visual world models predict action-conditioned futures either as images or videos in observation space~\cite{bar2025navigation,bagchi2026walk} or as future states in learned representation spaces~\cite{lecun2022path,zhou2025dinowm,assran2025v,maes2026leworldmodel}.
Latent world models follow the latter approach and use predicted representations to evaluate candidate action sequences for tasks such as navigation and object manipulation~\cite{zhou2025dinowm,assran2025v,maes2026leworldmodel}.

Yet at test time, distribution shifts can degrade world-model predictions and affect the selection of candidate actions~\cite{bar2025navigation,wang2026adajepa}.
To mitigate this degradation, test-time adaptation (TTA) updates world models using interactions obtained in the target environment~\cite{wan2026worldagen}.
In closed-loop planning, AdaJEPA~\cite{wang2026adajepa} updates a latent world model from transitions observed after action execution.

As illustrated in Fig.~\ref{fig:overview}, each test-time update is computed from prediction errors on executed transitions, whereas subsequent planning uses the updated model to predict futures under unexecuted candidate action sequences.
These sequences may differ from the executed actions, and evaluating them requires multi-step predictions.
Updates computed from executed transitions do not necessarily improve these predictions.
We analyze this mismatch by comparing pre- and post-update predictions at the same planning state using identical candidate action sequences.
We find that updates reduce candidate prediction error on average, but their benefits weaken with larger differences from the preceding executed action and longer prediction horizons.
The fraction of candidate predictions degraded by each update also increases with action difference and prediction horizon.

Since these updates are computed only from executed transitions, we examine whether closed-loop planning can be improved by also supervising adaptation with the future observations that would result from executing candidate action sequences.
In our analysis, adding prediction losses for multi-step futures along the selected plan and for futures under unexecuted candidate actions improves closed-loop task success.
However, these ground-truth futures are unavailable at test time because the candidate action sequences have not been executed.
They can instead be obtained through simulator branching during training and used as counterfactual supervision.

We therefore propose \textbf{MeTAPlan} (\textbf{Me}ta-learned \textbf{T}est-time \textbf{A}daptation of World Models for \textbf{Plan}ning), which uses this supervision during meta-training to learn how strongly to apply updates computed from executed transitions.
MeTAPlan retains the baseline adaptation objective and scales the resulting updates with a separate factor for each parameter group.
A scaling model predicts these factors at each replanning step and is trained so that the scaled updates improve candidate predictions.
At test time, it requires no ground-truth candidate futures.

With AdaJEPA, MeTAPlan improves closed-loop task success over baseline test-time adaptation by 1.1, 3.0, and 5.6 percentage points on unseen object shapes, visual shifts, and unseen maze layouts, respectively.
An ablation further shows that counterfactual supervision during meta-training yields higher task success than supervision from executed transitions alone.
With DINO-WM, MeTAPlan also achieves slightly higher task success than baseline test-time adaptation.

Our contributions are as follows.
\begin{itemize}
\item We show that test-time updates computed from executed transitions yield smaller reductions in candidate prediction error and degrade a larger fraction of predictions as candidate actions differ more from the preceding executed action and as prediction horizons increase.

\item We propose MeTAPlan, which uses counterfactual supervision from ground-truth candidate futures during meta-training to learn parameter-group-wise scaling of updates computed from executed transitions, without requiring these futures at test time.

\item With AdaJEPA, MeTAPlan improves closed-loop task success over baseline test-time adaptation across three distribution shifts, and ablations show that supervision from candidate futures and group-wise scaling each contribute to its performance.
\end{itemize}

\section{Related Work}
\label{sec:related}

\subsection{World Models for Visual Planning}
\label{sec:related_wm}

Visual world models predict action-conditioned futures in observation space~\cite{bar2025navigation,rigter2025avid,huang2026vidworld,zhu2025irasim,zhang2026world} or learned representation spaces~\cite{hafner2019learning,lecun2022path,assran2025v,maes2026leworldmodel}.
Latent world models enable planning without reconstructing future observations.

DINO-WM~\cite{zhou2025dinowm} learns action-conditioned dynamics over pretrained DINOv2~\cite{oquab2024dinov} patch features and performs goal-conditioned planning through action sequence optimization.
V-JEPA 2-AC~\cite{assran2025v} learns an action-conditioned predictor over pretrained visual representations, while LeWorldModel~\cite{maes2026leworldmodel} jointly learns representations and dynamics from pixels.
Other work addresses multi-step and long-horizon prediction~\cite{gao2026fast,Zhang_2026_CVPR} and action controllability~\cite{shi2026overcoming}.
Parthasarathy et al.~\cite{parthasarathy2025closing} study the gap between next-state prediction training and gradient-based action optimization at test time.
We instead examine how test-time updates affect predictions required for subsequent planning.

\subsection{Test-Time Adaptation for World Models}
\label{sec:related_tta}

Test-time adaptation updates pretrained models using unlabeled test data under distribution shifts~\cite{sun2020test,wang2021tent,chen2022contrastive,zhang2023domainadaptor}.
Continual test-time adaptation extends this to sequentially arriving data through repeated online updates~\cite{wang2022continual,niu2022efficient}.

For world models, test-time interaction can provide signals for adapting model parameters or correcting subsequent predictions~\cite{yuan2026adaworldpolicy,an2026feedback}.
WorldAgen~\cite{wan2026worldagen} performs test-time training on target-environment transitions, while SimDist~\cite{levy2026simulation} uses supervised fine-tuning of latent dynamics on real-world interaction for online planning.
Most relevant to our setting, AdaJEPA~\cite{wang2026adajepa} updates a latent world model from executed transitions during closed-loop model predictive control and retains adapted parameters across replanning steps.
More recent approaches include lightweight residual corrections~\cite{soni2026sandwich}, persistent test-time training across episodes~\cite{zhang2026jepa}, and OpTTA~\cite{mete2026adapt}, which augments the prediction loss on executed transitions with an optimistic goal-reaching cost evaluated on model-predicted candidate rollouts.
We instead analyze how updates computed from executed transitions affect predictions under unexecuted candidate action sequences.
Our method retains the baseline test-time adaptation objective.

\subsection{Meta-Learned Model Adaptation}
\label{sec:related_meta}

Meta-learning uses experience across related tasks to enable rapid adaptation~\cite{ravi2017optimization,finn2017model,hospedales2021meta}.
MAML~\cite{finn2017model} meta-learns an initialization for gradient-based adaptation.
Subsequent methods learn update directions and learning rates~\cite{li2017meta}, gradient transformations~\cite{park2019meta}, or recurrent update rules~\cite{andrychowicz2016learning}.
ALFA~\cite{baik2020meta} predicts per-step learning rates and weight-decay coefficients from current model weights and gradients.

Meta-learning has also been applied to test-time and online adaptation.
MT3~\cite{bartler2022mt3} meta-trains a model for self-supervised test-time adaptation to distribution shifts.
In model-based control, meta-learning has been used to adapt dynamics models from recent interactions~\cite{clavera2018learning,nagabandi2018deep}.
Unlike these methods, we use ground-truth futures of unexecuted candidate actions as counterfactual supervision to meta-learn how to scale test-time updates.
\section{Problem Formulation}
\label{sec:problem}

We consider closed-loop planning with a latent world model that is sequentially adapted using test-time interaction.
Let $t$ denote the replanning step and $o_t$ the current visual observation. 
The model consists of an encoder $\mathrm{Enc}_{\psi_t}$ and an action-conditioned predictor $F_{\theta_t}$, with parameters $\Theta_t=(\psi_t,\theta_t)$.
The encoder maps the current observation to a latent representation $z_t=\mathrm{Enc}_{\psi_t}(o_t)$.
For simplicity, we omit the history of latent states and actions from the notation.

\paragraph{Closed-Loop Planning.}
At each replanning step, the planner evaluates multiple candidate action sequences by recursively predicting their future latent states.
Let $\mathbf{a}_t^{(j)}=(a_{t,1}^{(j)},\ldots,a_{t,H}^{(j)})$ denote the $j$-th candidate action sequence, where $H$ is the planning horizon in world-model prediction steps.
Each $a_{t,k}^{(j)}$ denotes the action chunk corresponding to one prediction step.
For arbitrary model parameters $\Theta=(\psi,\theta)$, let $\hat{z}_{t,j,h}(\Theta)$ denote the latent state predicted at horizon $h$.
It is obtained by recursively applying $F_{\theta}$ from $\mathrm{Enc}_{\psi}(o_t)$ under the first $h$ action chunks of $\mathbf{a}_t^{(j)}$.
Based on these predictions, the planner selects a sequence, executes its first action chunk, observes $o_{t+1}$, and replans~\cite{zhou2025dinowm,wang2026adajepa}.

\paragraph{Sequential Test-Time Adaptation.}
Following the closed-loop adaptation setting of AdaJEPA~\cite{wang2026adajepa}, executed transitions provide self-supervision for updating the world model.
After observing $o_{t+1}$, the newly observed transition is added to an adaptation buffer $\mathcal{B}_{t+1}$ containing recent executed transitions.
The baseline adaptation procedure produces the updated parameters and corresponding update:
\begin{equation}
\Theta_{t+1}^{\mathrm{base}}
=
\mathcal{U}
\left(
\Theta_t,
\mathcal{B}_{t+1}
\right),
\qquad
\Delta\Theta_t^{\mathrm{base}}
=
\Theta_{t+1}^{\mathrm{base}}-\Theta_t.
\label{eq:baseline_update}
\end{equation}
Here, $\mathcal{U}$ denotes the baseline adaptation procedure, which updates its designated parameter subset using latent prediction errors on executed transitions while leaving the remaining parameters fixed.
Adapted parameters are retained across replanning steps within an episode and reset to their pretrained values at the beginning of each episode.
We refer to this sequential adaptation procedure as \emph{Baseline TTA}.

\paragraph{Effect of an Update on Candidate Predictions.}
To quantify how the baseline update affects the predictions required for subsequent planning, we compare the pre-update model $\Theta_t$ and the updated model $\Theta_{t+1}^{\mathrm{base}}$ at the same planning state $o_{t+1}$.
Both models are evaluated using the same observation history and candidate action sequences.

For each candidate $j$, we obtain its ground-truth future by executing $\mathbf{a}_{t+1}^{(j)}$ from the same underlying environment state.
Let $z_{t+1,j,h}^{\mathrm{gt}}$ denote the latent representation of the resulting future observation at horizon $h$.
For the primary predictor-only analysis in Sec.~\ref{sec:analysis_setup}, we use the pretrained encoder to keep the target representation fixed across pre- and post-update evaluations.
During meta-training, the corresponding representations are computed using the updated encoder, as described in Sec.~\ref{sec:method_meta}.
We measure the prediction error as:
\begin{equation}
\mathcal{E}_{t+1,j,h}(\Theta)
=
\ell
\left(
\hat{z}_{t+1,j,h}(\Theta),
z_{t+1,j,h}^{\mathrm{gt}}
\right),
\label{eq:prediction_error}
\end{equation}
where $\ell$ denotes latent-space mean-squared error.
Ground-truth candidate futures require simulator branching and are used for analysis and meta-training, but not by the proposed method at test time.

We then quantify the effect of the baseline update by the reduction in prediction error:
\begin{equation}
\Delta\mathcal{E}_{t,j,h}
=
\mathcal{E}_{t+1,j,h}(\Theta_t)
-
\mathcal{E}_{t+1,j,h}(\Theta_{t+1}^{\mathrm{base}}).
\label{eq:update_effect}
\end{equation}
A positive value indicates that the update reduces prediction error, while a negative value indicates that it degrades the prediction.
In the primary predictor-only analysis, the planning state, candidate action sequences, and target representation are fixed between evaluations, allowing $\Delta\mathcal{E}_{t,j,h}$ to isolate the effect of $\Delta\Theta_t^{\mathrm{base}}$ on candidate predictions.

\begin{figure*}[t]
    \centering
    \includegraphics[width=0.93\textwidth]{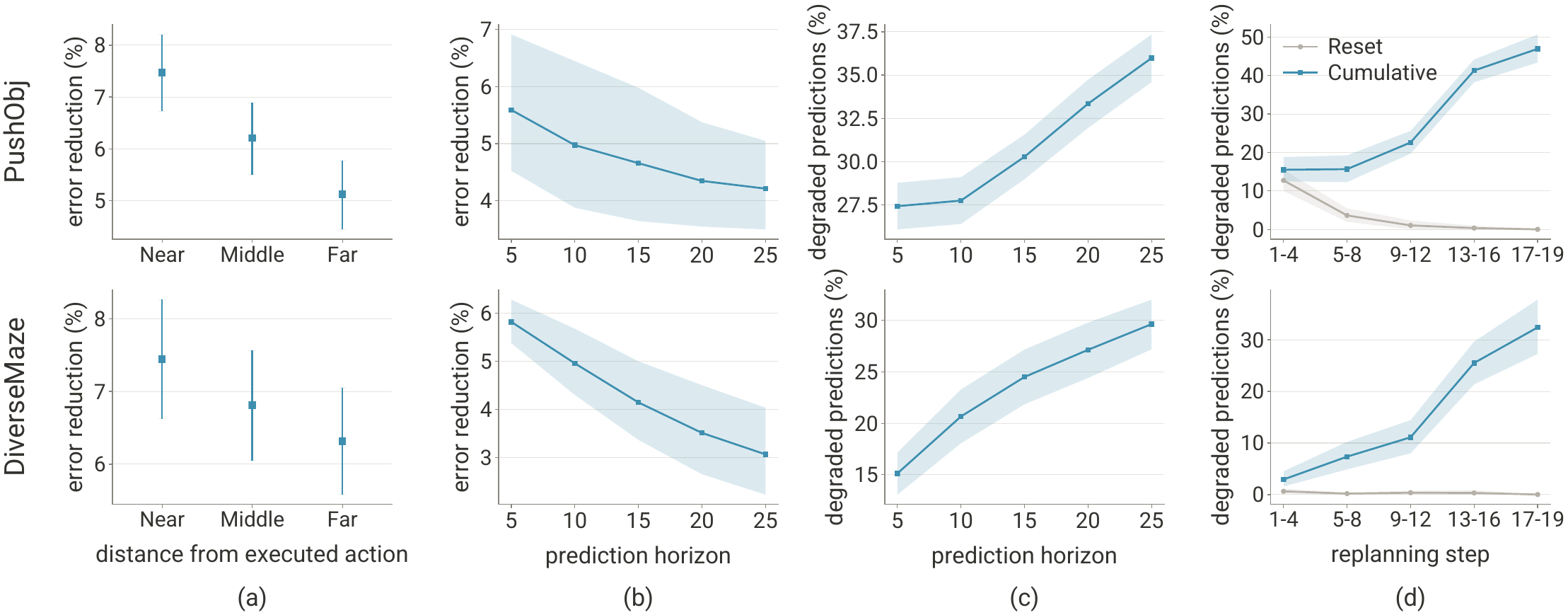}
    \caption{%
    \textbf{Effects of individual test-time updates on candidate predictions.}
    Pre- and post-update predictions are evaluated at the same planning state using the same unexecuted candidate action sequences.
    \textbf{(a)} Relative reduction in prediction error by action difference from the preceding executed action chunk.
    \textbf{(b)} Relative reduction in prediction error across prediction horizons.
    \textbf{(c)} Fraction of degraded predictions across prediction horizons.
    \textbf{(d)} Fraction of candidate predictions degraded by each update across adaptation stages at a horizon of five environment steps.
    \emph{Reset} recomputes each update from the pretrained model using the same adaptation buffer, whereas \emph{Cumulative} retains previous updates.
    Error bars and shading denote 95\% bootstrap confidence intervals.
    }
    \label{fig:update_transfer_analysis}
\end{figure*}

\section{Analysis of Test-Time Updates for Planning}
\label{sec:analysis}

We analyze how test-time updates computed from executed transitions affect the predictions required for subsequent planning across action differences, prediction horizons, and stages of sequential adaptation.
We then examine whether additional future supervision improves closed-loop planning and whether ground-truth candidate futures can guide the scaling of baseline updates.

\subsection{Analysis Setup}
\label{sec:analysis_setup}

We conduct our primary analysis in the AdaJEPA test-time adaptation setting~\cite{wang2026adajepa}.
We use PushObj~\cite{chi2025diffusion,baldassarre2025back} for object manipulation and Diverse PointMaze (\emph{DiverseMaze})~\cite{fu2020d4rl,wang2026adajepa} for navigation.
We analyze out-of-distribution settings in both environments, using unseen object shapes in PushObj and held-out maze layouts in DiverseMaze.
Following the baseline setting, planning uses the Cross-Entropy Method (CEM).
We evaluate candidate action sequences from the final CEM iteration and obtain their ground-truth futures by branching the simulator from the same underlying environment state.

To isolate the effect of individual updates, we evaluate pre- and post-update predictions at the same planning states using the same candidate action sequences.
These planning states, adaptation buffers, and candidates are collected with the frozen pretrained model and shared across update conditions.
We keep the encoder fixed and adapt only the predictor to separate the effects of predictor updates from changes in latent representations.
Ground-truth future observations are encoded with the pretrained encoder so that pre- and post-update prediction errors are evaluated against the same targets in a fixed latent representation space.
One world-model prediction step corresponds to five environment steps.

We report the relative reduction in prediction error as $100\,\mathbb{E}[\Delta\mathcal{E}_{t,j,h}]/\mathbb{E}[\mathcal{E}_{t+1,j,h}(\Theta_t)]$ and the fraction of degraded predictions with $\Delta\mathcal{E}_{t,j,h}<0$.
Further experimental and statistical details are provided in the supplementary material.

\subsection{Effects Across Action Differences and Prediction Horizons}
\label{sec:analysis_action_horizon}

We first examine how the effect of a test-time update changes with action difference.
At each planning state, we group candidate sequences into \emph{Near}, \emph{Middle}, and \emph{Far} by the normalized action-space distance between their first action chunk and the preceding executed action chunk.
For Fig.~\ref{fig:update_transfer_analysis}(a), we compute the relative reduction separately for each group within each planning state, then average across states containing all three groups.
We evaluate predictions one world-model prediction step ahead.
Figure~\ref{fig:update_transfer_analysis}(a) shows that the updates remain beneficial on average, but their benefit weakens as the action difference increases.
On PushObj, the relative reduction in prediction error decreases from $7.48\%$ for the Near group to $5.12\%$ for the Far group.
On DiverseMaze, it decreases from $7.44\%$ to $6.32\%$.
The fraction of degraded predictions also increases from Near to Far candidates, from $25.44\%$ to $29.87\%$ on PushObj and from $15.34\%$ to $16.92\%$ on DiverseMaze, as shown in the supplementary material.

We then examine how the effect of an update changes with prediction horizon.
Figure~\ref{fig:update_transfer_analysis}(b) shows that the relative reduction in prediction error decreases with prediction horizon in both environments.
On PushObj, it decreases from $5.59\%$ at five environment steps to $4.21\%$ at 25 steps.
Meanwhile, the fraction of degraded predictions increases from $27.43\%$ to $35.98\%$, as shown in Fig.~\ref{fig:update_transfer_analysis}(c).
DiverseMaze exhibits the same overall trends.
These results show that the benefits of test-time updates diminish as candidate actions differ more from executed actions and prediction horizons increase.

\subsection{Individual Update Effects Across Sequential Adaptation}
\label{sec:analysis_accumulation}

Because Baseline TTA retains adapted parameters across replanning steps, we examine how previous updates change the effects of subsequent updates on predictions.
Figure~\ref{fig:update_transfer_analysis}(d) compares \emph{Reset}, which recomputes each update from the pretrained model using the same adaptation buffer, with \emph{Cumulative}, which retains previous updates as in Baseline TTA.

Under Reset, the fraction of predictions degraded by each update remains low at later stages of sequential adaptation.
Under Cumulative, this fraction increases from $15.66\%$ at replanning steps 5\textendash8 to $46.92\%$ at steps 17\textendash19 on PushObj, and from $7.36\%$ to $32.40\%$ on DiverseMaze.

Since Reset and Cumulative share the same planning states, adaptation buffers, and candidate action sequences at each stage, their differences reflect whether previous updates are retained.
The fraction of degraded predictions measures how often an individual update worsens candidate predictions relative to its pre-update model, rather than the overall prediction quality of the adapted model.
Although Reset yields a lower fraction of degraded predictions at later stages, Baseline TTA achieves higher closed-loop task success than Reset (Table~\ref{tab:main_results}).

The supplementary material also examines baseline updates to both the encoder and predictor with AdaJEPA, using the same parameter subset as MeTAPlan, and predictor-only updates with DINO-WM on PushObj.
Both analyses show similar qualitative trends across action differences, prediction horizons, and adaptation stages.
The AdaJEPA results with encoder updates require caution because pre- and post-update prediction errors are measured in different latent representation spaces.

\subsection{Future Supervision and Update Scaling}
\label{sec:analysis_supervision}

Since baseline updates are computed only from executed transitions, we examine whether additional supervision from ground-truth futures beyond the executed transition can improve closed-loop planning.
We conduct this experiment on PushObj.
Starting from Baseline TTA, we separately add prediction losses for multi-step futures along the selected plan and for futures under unexecuted candidate actions at the shortest prediction horizon.
These additions extend supervision across prediction horizons and candidate actions, respectively.
Relative to Baseline TTA, the former improves task success by $1.35$ percentage points and the latter by $0.62$ points.
Combining both losses with multi-step prediction losses under unexecuted candidate actions yields a $2.42$-point improvement over Baseline TTA.
However, these futures are unavailable at test time because they have not yet been observed.

Adding these prediction losses changes the baseline adaptation objective and the resulting updates.
We instead examine whether ground-truth candidate futures can guide the scaling of baseline updates.
For this offline analysis on PushObj, we keep the encoder fixed and select scaling factors for five predictor parameter groups from a grid ranging from 0 to 6.
At each planning state, scaling factors are selected using one subset of candidate action sequences and evaluated on the remaining candidates.
At 25 environment steps, the relative reduction in prediction error rises from $4.21\%$ for the baseline update without scaling to $12.42\%$ with a shared scale and $17.72\%$ with group-wise scaling.
The selected scaling factors also vary across planning states within the same adaptation stage (see supplementary material).
These results show that ground-truth candidate futures can guide group-wise scaling of baseline updates.
\begin{figure*}[t]
    \centering
    \includegraphics[width=0.95\textwidth]{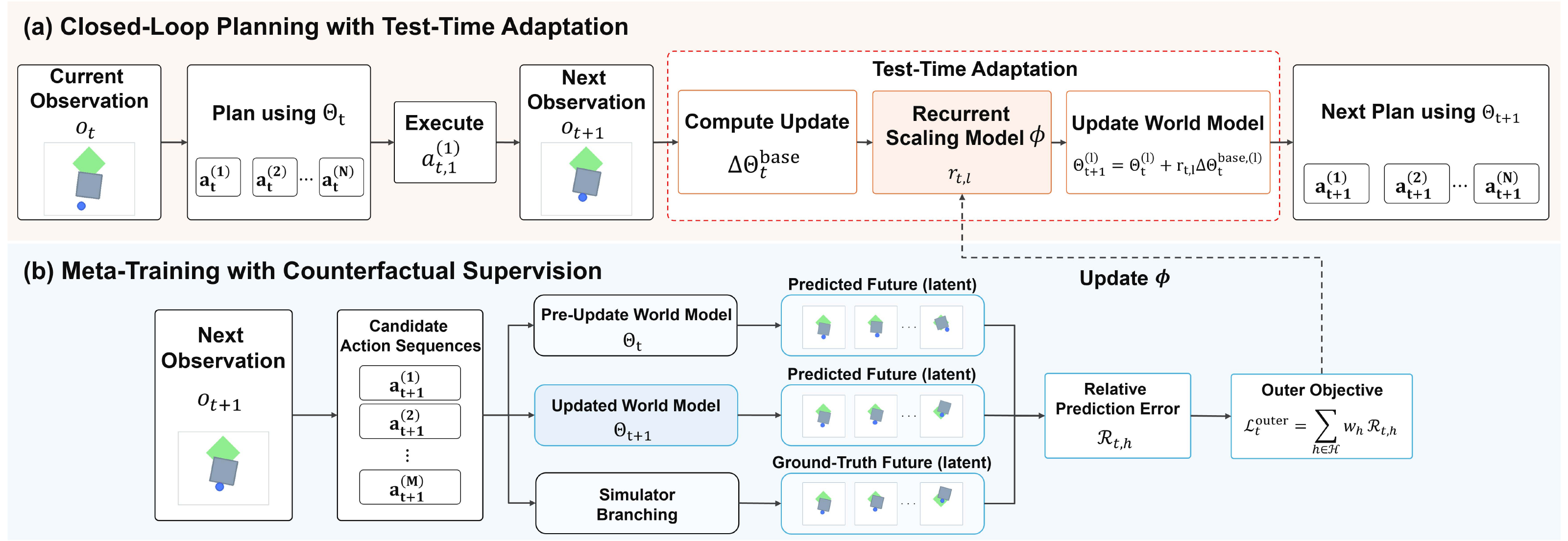}
    \caption{%
    \textbf{Meta-learning update scaling from candidate futures.}
    (a) A recurrent model scales baseline updates from executed transitions by parameter group.
    (b) Pre- and post-update models predict from the same observation under identical candidate action sequences.
    Ground-truth future observations from simulator branching are encoded with the updated encoder as shared latent targets.
    Relative prediction errors across horizons supervise the scaling model.
    Scene images are illustrative, not decoded model predictions.%
    }
    \label{fig:method}
\end{figure*}

\section{Method}
\label{sec:method}

Building on the future-supervision and update-scaling analyses in Sec.~\ref{sec:analysis_supervision}, we propose MeTAPlan to learn parameter-group-wise scaling of baseline test-time updates.
Ground-truth candidate futures provide counterfactual supervision for the scaling model during meta-training and are not required at test time (Fig.~\ref{fig:method}).

\subsection{Parameter-Group-Wise Update Scaling}
\label{sec:method_scaling}

MeTAPlan retains the baseline adaptation procedure and scales its parameter updates separately for each parameter group.
For AdaJEPA, we partition the parameters updated by the baseline procedure into five predictor groups and three encoder groups.
The predictor groups cover the final Transformer block and output LayerNorm, while the encoder groups cover the encoder projection head.
For DINO-WM, we scale five predictor groups while keeping the encoder fixed.
Let $\Theta_t^{(l)}$ denote the parameters of group $l$ and $\Delta\Theta_t^{\mathrm{base},(l)}$ their update computed by the baseline procedure in Eq.~\eqref{eq:baseline_update}.
We apply:
\begin{equation}
\Theta_{t+1}^{(l)}
=
\Theta_t^{(l)}
+
r_{t,l}\Delta\Theta_t^{\mathrm{base},(l)}.
\label{eq:method_scaled_update}
\end{equation}

The variation in selected scaling factors across planning states (Sec.~\ref{sec:analysis_supervision}) motivates predicting these factors from current adaptation information.
We use a recurrent model (\emph{Recurrent}) to retain information across replanning steps.
For Recurrent, the input features $\widetilde{x}_{t,l}$ include the standardized log RMS of gradients, the cosine similarity between the baseline update and the displacement from pretrained parameters, and action features shared across groups.
The action features summarize recently executed actions, the planner's mean action sequence, and the variation among the final CEM candidates.
We feed $\widetilde{x}_{t,l}$ and a learned group embedding $e_l$ into a GRU~\cite{cho2014learning,chung2014empirical}:
\begin{equation}
\begin{aligned}
h_{t,l}
&=
\mathrm{GRU}_{\phi}
\left(
[\widetilde{x}_{t,l},e_l],
h_{t-1,l}
\right),\\
s_{t,l}
&=
f_{\phi}(h_{t,l}),\\
r_{t,l}
&=
c\sigma(s_{t,l}-\log(c-1)).
\end{aligned}
\label{eq:method_scale}
\end{equation}
The GRU and readout are shared across groups, with group-specific embeddings and hidden states.
The bound $c>1$ gives $0<r_{t,l}<c$, and setting $s_{t,l}=0$ for all groups yields $r_{t,l}=1$, recovering the baseline update.
Hidden states are retained across replanning steps and reset at the beginning of each episode.
We also evaluate a simpler variant (\emph{Static}) that learns fixed group-wise scaling factors using the same meta-training objective.

\subsection{Meta-Learning from Candidate Futures}
\label{sec:method_meta}

We meta-train on closed-loop trajectories generated by the learned adaptation procedure, allowing earlier updates to influence subsequent adaptation.
At the next planning state, we sample $M$ candidate action sequences and obtain their ground-truth futures by branching the simulator from the same environment state.
We evaluate the pre- and post-update models on the same planning state and candidates.
Ground-truth future observations are encoded with the updated encoder to define targets in the post-update model's latent space.
These targets are detached and shared between pre- and post-update evaluations.
Using the prediction error in Eq.~\eqref{eq:prediction_error}, we compute the ratio of mean post- and pre-update errors at horizon $h$:
\begin{equation}
\mathcal{R}_{t,h}
=
\frac{
\frac{1}{M}
\sum_{j=1}^{M}
\mathcal{E}_{t+1,j,h}(\Theta_{t+1})
}{
\operatorname{sg}
\left(
\frac{1}{M}
\sum_{j=1}^{M}
\mathcal{E}_{t+1,j,h}(\Theta_t)
\right)
}.
\label{eq:method_relative_error}
\end{equation}
Here, $\operatorname{sg}(\cdot)$ denotes stop-gradient.
The quantity $1-\mathcal{R}_{t,h}$ measures relative prediction-error reduction against the shared latent targets.
When the encoder is adapted, these targets depend on the updated encoder, so the ratio does not isolate prediction improvements in a fixed latent representation space, unlike the predictor-only analysis in Sec.~\ref{sec:analysis_setup}.
With horizons $\mathcal{H}=\{1,2,3,4,5\}$ in world-model prediction steps (5 to 25 environment steps) and normalized inverse-horizon weights $w_h=h^{-1}/\sum_{h'\in\mathcal{H}}{h'}^{-1}$, the outer objective is:
\begin{equation}
\mathcal{L}^{\mathrm{outer}}_t
=
\sum_{h\in\mathcal{H}}
w_h\mathcal{R}_{t,h}.
\label{eq:method_outer}
\end{equation}
Normalizing by the pre-update error reduces the influence of differences in error magnitude across prediction horizons and adaptation stages.
The inverse-horizon weights emphasize shorter predictions on which longer rollouts depend.

We optimize the scaling parameters $\phi$ using truncated backpropagation through time over $K$ consecutive replanning steps.
Within each segment, gradients from later prediction errors propagate through earlier updates and, for Recurrent, hidden states.
Gradients are truncated at segment boundaries, while adapted parameters and hidden states are retained.
We do not differentiate through the planner or simulator.

At test time, the learned scaling model remains fixed while the world model adapts from executed transitions without ground-truth candidate futures.
\begin{table*}[t]
\centering
\caption{%
\textbf{Closed-loop planning under distribution shifts with AdaJEPA.}
Task success rate (\%, mean $\pm$ std.) within 20 replanning steps.
Standard deviations are computed across ten evaluation seeds for PushObj and PushT, and ten groups of 50 tasks for DiverseMaze.%
}
\label{tab:main_results}
\small
\setlength{\tabcolsep}{5pt}
\begin{tabular}{lccc}
\toprule
Method
& \shortstack{PushObj\\Unseen Shapes $\uparrow$}
& \shortstack{PushT\\Visual Shifts $\uparrow$}
& \shortstack{DiverseMaze\\Unseen Layouts $\uparrow$} \\
\midrule
Frozen
& $31.3$\,{\scriptsize$(\pm 3.0)$}
& $46.7$\,{\scriptsize$(\pm 4.0)$}
& $46.0$\,{\scriptsize$(\pm 6.9)$} \\
Reset
& $34.4$\,{\scriptsize$(\pm 3.6)$}
& $47.7$\,{\scriptsize$(\pm 4.3)$}
& $52.2$\,{\scriptsize$(\pm 5.6)$} \\
Baseline TTA
& $43.1$\,{\scriptsize$(\pm 4.1)$}
& $55.8$\,{\scriptsize$(\pm 4.1)$}
& $54.2$\,{\scriptsize$(\pm 6.9)$} \\
Baseline TTA (learned scalar)
& $40.2$\,{\scriptsize$(\pm 3.9)$}
& $58.1$\,{\scriptsize$(\pm 3.8)$}
& $51.4$\,{\scriptsize$(\pm 5.3)$} \\
Baseline TTA (additional data)
& $41.0$\,{\scriptsize$(\pm 3.3)$}
& $56.8$\,{\scriptsize$(\pm 2.6)$}
& $58.0$\,{\scriptsize$(\pm 4.1)$} \\
\arrayrulecolor{black!35}
\midrule
\arrayrulecolor{black}
MeTAPlan (Static)
& $43.9$\,{\scriptsize$(\pm 2.8)$}
& $57.6$\,{\scriptsize$(\pm 3.4)$}
& $57.3$\,{\scriptsize$(\pm 4.9)$} \\
MeTAPlan (Recurrent)
& $\mathbf{44.2}$\,{\scriptsize$(\pm 3.0)$}
& $\mathbf{58.8}$\,{\scriptsize$(\pm 3.4)$}
& $\mathbf{59.8}$\,{\scriptsize$(\pm 5.1)$} \\
\bottomrule
\end{tabular}
\end{table*}

\begin{table}[t]
\centering
\caption{%
\textbf{Closed-loop planning with DINO-WM on the unseen I shape.}
Task success rate (\%, mean $\pm$ std.) within 20 replanning steps across ten evaluation seeds.%
}
\label{tab:dinowm_results}
\small
\setlength{\tabcolsep}{5pt}
\begin{tabular}{lc}
\toprule
Method & PushObj Unseen I Shape $\uparrow$ \\
\midrule
Frozen
& $9.8$\,{\scriptsize$(\pm 4.7)$} \\
Reset
& $11.2$\,{\scriptsize$(\pm 4.8)$} \\
Baseline TTA
& $16.4$\,{\scriptsize$(\pm 7.9)$} \\
Baseline TTA (additional data)
& $9.7$\,{\scriptsize$(\pm 2.7)$} \\
\arrayrulecolor{black!35}
\midrule
\arrayrulecolor{black}
MeTAPlan (Static)
& $15.7$\,{\scriptsize$(\pm 5.2)$} \\
MeTAPlan (Recurrent)
& $\mathbf{16.9}$\,{\scriptsize$(\pm 4.8)$} \\
\bottomrule
\end{tabular}
\end{table}

\begin{table}[t]
\centering
\caption{%
\textbf{Ablation of update scaling.}
Task success rate (\%, mean $\pm$ std.) on validation sets within 20 replanning steps.
Standard deviations for learned variants are computed across three meta-training seeds.%
}
\label{tab:ablation}
\small
\setlength{\tabcolsep}{5pt}
\begin{tabular}{lcc}
\toprule
Method
& \shortstack{PushObj\\Unseen Shapes $\uparrow$}
& \shortstack{DiverseMaze\\Unseen Layouts $\uparrow$} \\
\midrule
Baseline TTA
& $42.0$ & $54.2$ \\
Shared
& $39.8$\,{\scriptsize$(\pm 2.2)$}
& $57.0$\,{\scriptsize$(\pm 1.0)$} \\
Executed-only
& $40.1$\,{\scriptsize$(\pm 0.7)$}
& $52.6$\,{\scriptsize$(\pm 0.1)$} \\
\arrayrulecolor{black!35}
\midrule
\arrayrulecolor{black}
MeTAPlan (Static)
& $42.2$\,{\scriptsize$(\pm 2.3)$}
& $59.4$\,{\scriptsize$(\pm 0.5)$} \\
MeTAPlan (Recurrent)
& $\mathbf{43.2}$\,{\scriptsize$(\pm 1.1)$}
& $\mathbf{60.7}$\,{\scriptsize$(\pm 1.2)$} \\
\bottomrule
\end{tabular}
\end{table}

\section{Experiments}
\label{sec:experiments}

\subsection{Experimental Setup}
\label{sec:experiments_setup}

\paragraph{World Models and Tasks.}
We evaluate MeTAPlan with AdaJEPA~\cite{wang2026adajepa} on object manipulation and navigation, and with DINO-WM~\cite{zhou2025dinowm} on object manipulation.
For PushObj~\cite{chi2025diffusion,baldassarre2025back}, we train three AdaJEPA world models from scratch on the same training set using different random seeds.
The pretraining set contains 4,000 trajectories per shape (T, L, Z, and +), generated following AdaJEPA~\cite{wang2026adajepa}.
We evaluate these models on three unseen shapes (I, small tee, and square).
For visual shifts, we use the released AdaJEPA checkpoint trained on the T shape and evaluate Gaussian blur, salt-and-pepper noise, dark lighting, and color changes to the agent, block, and anchor.
For navigation, we use five held-out DiverseMaze layouts, following the AdaJEPA evaluation setting~\cite{wang2026adajepa}.
For DINO-WM, we use the released PushT checkpoint trained on the T shape and evaluate the unseen I shape in PushObj.
For meta-training, we use additional interaction data from the four PushObj pretraining shapes, the T shape without corruption for PushT visual shifts and DINO-WM, and 40 newly generated DiverseMaze layouts.
The unseen shapes, visual shifts, and held-out test layouts are excluded from meta-training.

\paragraph{Baselines.}
\emph{Frozen} uses the pretrained model without adaptation.
\emph{Reset} recomputes each update from the pretrained model using the current adaptation buffer without retaining previous updates.
\emph{Baseline TTA} retains adapted parameters across replanning steps, following the original adaptation procedure for AdaJEPA~\cite{wang2026adajepa} and adapting only the predictor for DINO-WM.
For AdaJEPA, \emph{Baseline TTA (learned scalar)} learns a fixed scaling factor shared across parameter groups and replanning steps by minimizing the AdaJEPA prediction loss on subsequently executed transitions using the same meta-training tasks as MeTAPlan.
To control for the additional interaction data used in meta-training, \emph{Baseline TTA (additional data)} applies Baseline TTA to world models fine-tuned using the same additional interaction data (see supplementary material).
We report two MeTAPlan variants, \emph{Static} and \emph{Recurrent} (Sec.~\ref{sec:method_scaling}).

\paragraph{Evaluation Protocol.}
We evaluate task success within 20 replanning steps.
We use the validation set for method selection and ablation studies, and report the final comparisons on the test set.
Validation and test tasks are disjoint, and the ten DiverseMaze validation layouts do not overlap with the 40 meta-training or five test layouts.
For AdaJEPA, we select the scaling bound $c$ on the validation set, using $c=6$ for PushObj and PushT and $c=32$ for DiverseMaze.
For DINO-WM, we use $c=6$.
Further details are provided in the supplementary material.

\subsection{Planning Performance and Candidate Predictions}
\label{sec:experiments_main}

Tables~\ref{tab:main_results} and~\ref{tab:dinowm_results} report closed-loop task success under distribution shifts with AdaJEPA and DINO-WM, respectively.

With AdaJEPA, MeTAPlan (Recurrent) improves closed-loop task success over Baseline TTA by 1.1, 3.0, and 5.6 percentage points on unseen PushObj shapes, visual shifts, and unseen DiverseMaze layouts, respectively.
The largest gain is observed on DiverseMaze, where Recurrent reaches 59.8\%, compared with 57.3\% for Static and 58.0\% for the additional-data baseline.
Static also improves task success over Baseline TTA across all three settings, with performance close to Recurrent on PushObj.
The learned-scalar baseline improves over Baseline TTA only on visual shifts, where its success rate of 58.1\% is close to Recurrent's 58.8\%.
A single learned scaling factor does not reproduce MeTAPlan's gains on PushObj and DiverseMaze.
With DINO-WM on the unseen I shape, Recurrent achieves slightly higher task success than Baseline TTA (16.9\% versus 16.4\%), while the additional-data baseline achieves 9.7\%.
Further analyses, results, and computational costs are reported in the supplementary material.

\paragraph{Effect of Learned Update Scaling on Candidate Predictions.}
We further examine whether learned update scaling improves the candidate predictions analyzed in Sec.~\ref{sec:analysis_action_horizon}.
To evaluate this effect in a fixed latent representation space, we meta-train a predictor-only version of MeTAPlan with the encoder fixed and compare it with predictor-only Baseline TTA on the same PushObj planning states and candidates as in Fig.~\ref{fig:update_transfer_analysis}.
Learned scaling increases the relative reduction in prediction error and lowers the fraction of degraded predictions across all evaluated action-difference groups and prediction horizons, although the dependence on both remains.
For the Near and Far groups, the relative reduction increases from 7.48\% to 9.59\% and from 5.12\% to 6.72\%, respectively.
For Far candidates, the fraction of degraded predictions also decreases from 29.87\% to 26.99\% (see supplementary material).

\subsection{Qualitative Results}
\label{sec:experiments_qualitative}

\begin{figure}[t]
    \centering
    \includegraphics[width=0.98\columnwidth]{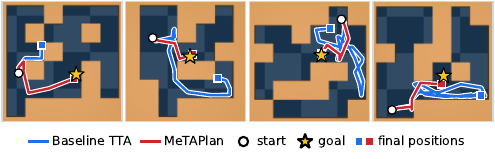}
    \caption{%
    \textbf{Qualitative examples on DiverseMaze.}
    Closed-loop trajectories of Baseline TTA (blue) and MeTAPlan (Recurrent, red) on four selected test tasks with held-out layouts.
    Circles, stars, and squares mark starting positions, goals, and final positions, respectively.%
    }
    \label{fig:qualitative_dm}
\end{figure}

Figure~\ref{fig:qualitative_dm} shows selected DiverseMaze tasks where MeTAPlan (Recurrent) succeeds within 20 replanning steps but Baseline TTA does not.
Additional examples on PushObj and DiverseMaze, including failures of MeTAPlan, are provided in the supplementary material.

\subsection{Ablation of Update Scaling}
\label{sec:experiments_ablation}

Table~\ref{tab:ablation} compares MeTAPlan (Recurrent) with Static, two ablation variants, and Baseline TTA on the PushObj and DiverseMaze validation sets.
For PushObj, the ablation uses one pretrained AdaJEPA world model (see supplementary material).
\emph{Shared} uses candidate-future supervision but applies a common scaling factor across parameter groups at each replanning step.
\emph{Executed-only} retains group-wise scaling but uses prediction errors on executed transitions instead of ground-truth candidate futures for meta-training.
Both variants otherwise follow the same training procedure as Recurrent.

Recurrent outperforms Shared and Executed-only across all three meta-training seeds in both settings.
Executed-only underperforms Baseline TTA in both, while Shared underperforms it on PushObj.
Recurrent also exceeds Static by 1.0 and 1.3 percentage points on PushObj and DiverseMaze, respectively.
These results show that both counterfactual supervision and group-wise scaling contribute to MeTAPlan's performance.

\subsection{Limitations}
\label{sec:experiments_limitations}

MeTAPlan shows limited improvement with DINO-WM and no clear improvement on PointMaze-Medium under dynamics shifts, where Baseline TTA also provides little gain (see supplementary material).
Our evaluation is limited to simulation, and meta-training relies on simulator branching for ground-truth candidate futures, although these are not needed at test time.
Real-world transfer and reduced reliance on simulator supervision remain future work.

\section{Conclusion}
\label{sec:conclusion}

We investigated how test-time updates computed from executed transitions affect predictions under the unexecuted candidate action sequences that planning evaluates.
These updates reduce candidate prediction error on average, but their benefits weaken with larger action differences and longer prediction horizons.
MeTAPlan uses counterfactual supervision during meta-training to learn parameter-group-wise scaling of these updates, without requiring ground-truth candidate futures at test time.
With AdaJEPA, it improves closed-loop task success over baseline test-time adaptation across three distribution shifts.
These findings suggest that learning how to apply test-time updates benefits from considering their effects on candidate predictions, rather than errors on executed transitions alone.

{
    \small
    \bibliographystyle{ieeenat_fullname}
    \bibliography{main}
}

\clearpage
\appendix
\maketitlesupplementary
\section{Introduction}
\label{sec:supp_introduction}

This supplementary material provides additional experimental details, analyses, and results supporting the main paper.
We also report paired confidence intervals for the main comparisons, implementation details, ablation studies, computational cost, and qualitative examples.

\section{Additional Experimental Details}

\subsection{Environments and Evaluation Protocol}
\label{sec:supp_environments}

For the analysis with AdaJEPA~\cite{wang2026adajepa} in Fig.~2 of the main paper, we evaluate PushObj~\cite{zhou2025dinowm,wang2026adajepa} and DiverseMaze~\cite{fu2020d4rl,wang2026adajepa}.
On PushObj, we consider 150 tasks, 50 for each of the three unseen object shapes (I, small tee, and square).
We use 100 episodes that last at least 20 replanning steps under the frozen pretrained model for all four panels.

On DiverseMaze, we consider 250 tasks on the five held-out layouts, generated using the AdaJEPA task sampler with five random seeds.
Panels (a) to (c) use 126 episodes lasting at least 15 replanning steps, while panel (d) uses 117 episodes that reach replanning step 19.

We also extend the PushObj analysis to DINO-WM~\cite{zhou2025dinowm} using the released PushT checkpoint and the same 150 tasks.
Because episode selection depends on the trajectories generated by each model, the DINO-WM analysis uses 113 episodes that last at least 20 replanning steps.

For closed-loop evaluation on PushT under visual shifts, we use the released AdaJEPA PushT checkpoint and T-shaped-object tasks from the official PushObj evaluation data.
We sample 50 tasks for each of ten evaluation seeds using the task sampling procedure of AdaJEPA.
We evaluate six visual shifts for up to 20 replanning steps.

For closed-loop evaluation, we first average task success rates over pretrained world models and meta-training or fine-tuning seeds, where applicable, within each evaluation seed or task group.
We then compute the mean and standard deviation across evaluation seeds or task groups.

\paragraph{Meta-Training Data and Splits.}
For PushObj, meta-training uses additional trajectories of the four training shapes (T, L, Z, and +).
Source trajectories are split before task generation to separate pretraining, meta-training, validation, and test data.
The PushObj validation set includes all seven shapes.
For PushT and DINO-WM, meta-training uses uncorrupted T-shape trajectories separate from evaluation tasks.
For DiverseMaze, meta-training uses 40 new layouts, with 10 separate validation layouts and five held-out test layouts.
For PointMaze-Medium, meta-training uses default dynamics, with separate validation and test tasks.

\paragraph{Fig.~2 Analysis Protocol.}
For Fig.~2 of the main paper, we use the released AdaJEPA checkpoints and collect planning states with the frozen pretrained models.
Each predictor-only update uses the five most recent executed transitions, and 200 candidate action sequences from the final CEM iteration are evaluated.
For Fig.~2(a), candidates are divided into \emph{Near}, \emph{Middle}, and \emph{Far} using the one-third and two-thirds quantiles of the Euclidean distance between their first action chunk and the preceding executed action chunk, computed in AdaJEPA's normalized action space.
The relative reduction in prediction error is computed within each group at each planning state and then averaged across states containing all three groups.
For Fig.~2(b), the relative reduction is instead computed as the ratio of mean error reduction to mean pre-update error across candidates and planning states.
The 95\% bootstrap confidence intervals are computed by resampling evaluation tasks, grouping episodes with the same start and goal on DiverseMaze.

\section{Additional Analysis}

\subsection{Action Differences and Degraded Predictions}
\label{sec:supp_action_degraded}

\begin{figure*}[t]
    \centering
    \includegraphics[width=0.8\textwidth]{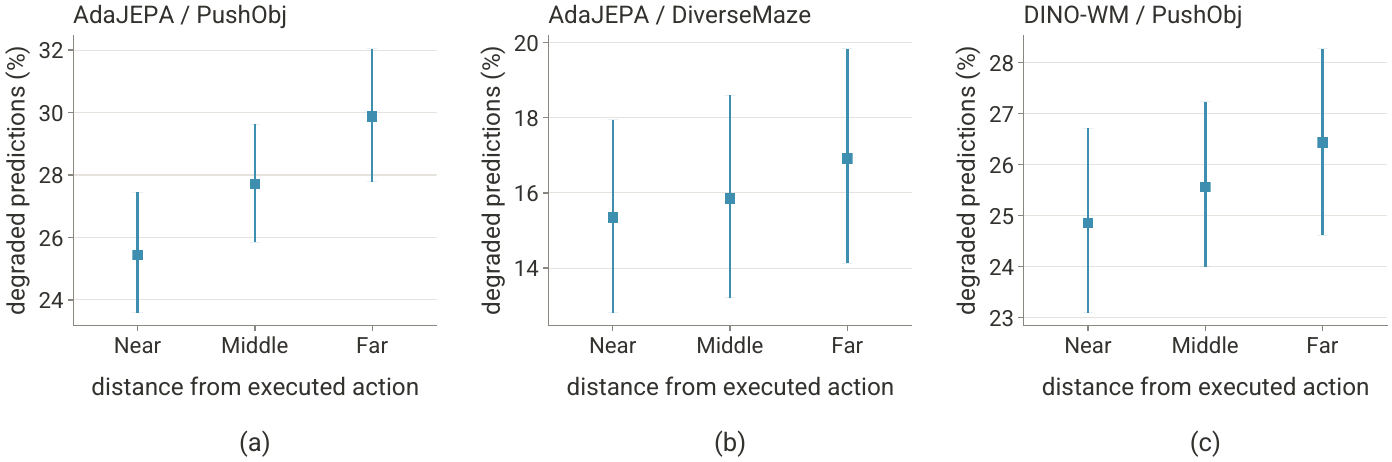}
    \caption{%
    \textbf{Fraction of degraded predictions by action difference.}
    \textbf{(a)} AdaJEPA on PushObj.
    \textbf{(b)} AdaJEPA on DiverseMaze.
    \textbf{(c)} DINO-WM on PushObj.
    Candidates are grouped into \emph{Near}, \emph{Middle}, and \emph{Far} by the normalized action-space distance between their first action chunk and the preceding executed action chunk.
    The fraction of degraded predictions is computed separately for each group within each planning state and then averaged across states containing all three groups.
    Predictions are evaluated five environment steps ahead under \emph{Cumulative} adaptation.
    Error bars denote 95\% bootstrap confidence intervals over evaluation tasks.
    }
    \label{fig:supp_action_degraded}
\end{figure*}

Figure~\ref{fig:supp_action_degraded} complements Fig.~2(a) of the main paper by showing how the fraction of degraded predictions varies with action difference.
With AdaJEPA, this fraction increases from $25.44\%$ for Near candidates to $29.87\%$ for Far candidates on PushObj, and from $15.34\%$ to $16.92\%$ on DiverseMaze.
With DINO-WM on PushObj, it increases from $24.85\%$ to $26.43\%$.
In all three settings, the 95\% bootstrap confidence intervals for the differences between Near and Far exclude zero.

\begin{figure*}[t]
    \centering
    \includegraphics[width=0.95\textwidth]{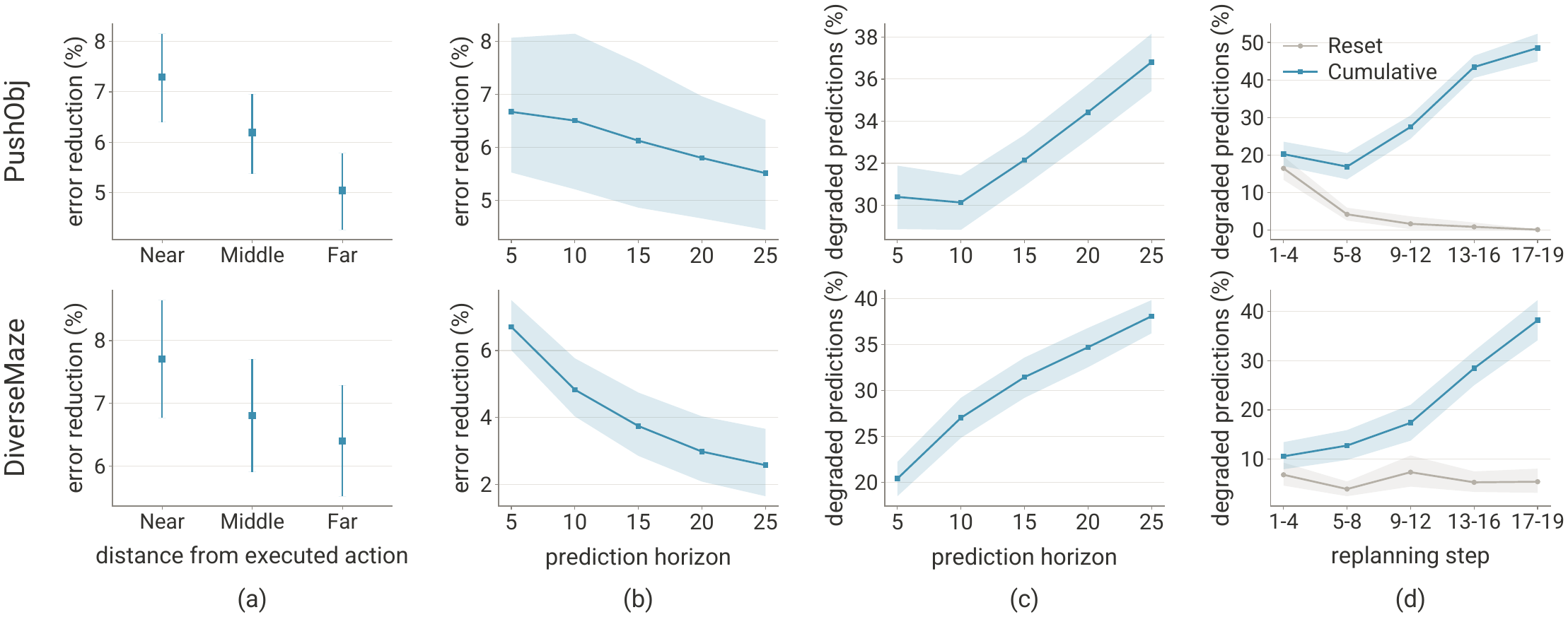}
    \caption{%
    \textbf{Effects of encoder and predictor updates on candidate predictions with AdaJEPA.}
    Results on PushObj ($n{=}100$ episodes) and DiverseMaze ($n{=}126$ episodes for (a) to (c), $n{=}117$ for (d)).
    Pre- and post-update predictions use the same planning states and candidate action sequences, while ground-truth future observations are encoded with the corresponding encoder before or after each update.
    \textbf{(a)} Relative reduction in prediction error by action difference from the preceding executed action chunk.
    \textbf{(b)} Relative reduction in prediction error across prediction horizons.
    \textbf{(c)} Fraction of degraded predictions across prediction horizons.
    \textbf{(d)} Fraction of candidate predictions degraded by each update across adaptation stages at a horizon of five environment steps.
    \emph{Reset} recomputes each update from the pretrained model using the same adaptation buffer, whereas \emph{Cumulative} retains previous updates.
    Error bars and shading denote 95\% bootstrap confidence intervals over evaluation tasks.
    }
    \label{fig:supp_encoder_updates}
\end{figure*}

\begin{figure*}[t]
    \centering
    \includegraphics[width=0.95\textwidth]{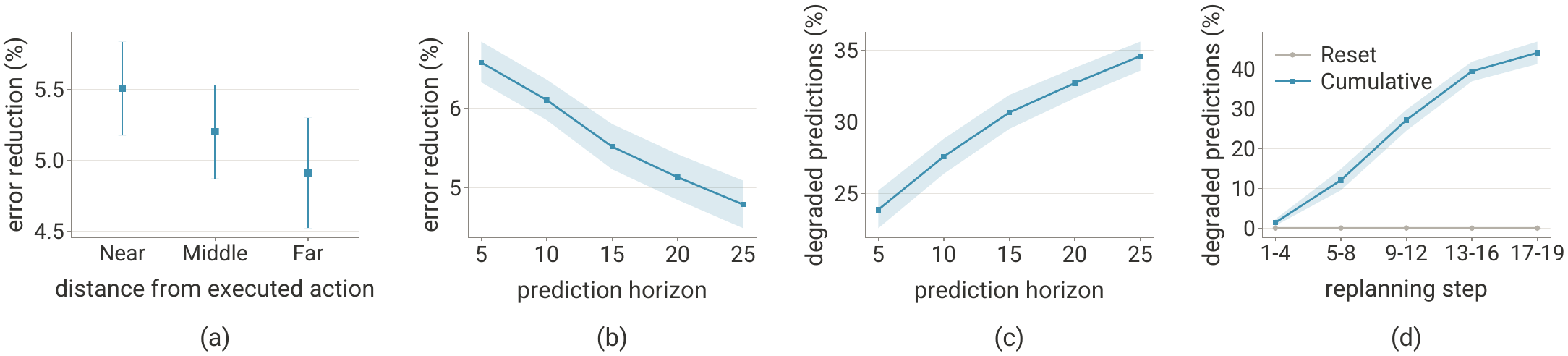}
    \caption{%
    \textbf{Effects of individual test-time updates on candidate predictions with DINO-WM.}
    Results on PushObj with three unseen object shapes ($n{=}113$ episodes).
    Pre- and post-update predictions are evaluated at the same planning state using the same unexecuted candidate action sequences.
    \textbf{(a)} Relative reduction in prediction error by action difference from the preceding executed action chunk.
    \textbf{(b)} Relative reduction in prediction error across prediction horizons.
    \textbf{(c)} Fraction of degraded predictions across prediction horizons.
    \textbf{(d)} Fraction of candidate predictions degraded by each update across adaptation stages at a horizon of five environment steps.
    \emph{Reset} recomputes each update from the pretrained model using the same adaptation buffer, whereas \emph{Cumulative} retains previous updates.
    Error bars and shading denote 95\% bootstrap intervals over episodes.%
    }
    \label{fig:supp_dinowm_analysis}
\end{figure*}

\begin{figure*}[t]
    \centering
    \includegraphics[width=0.95\textwidth]{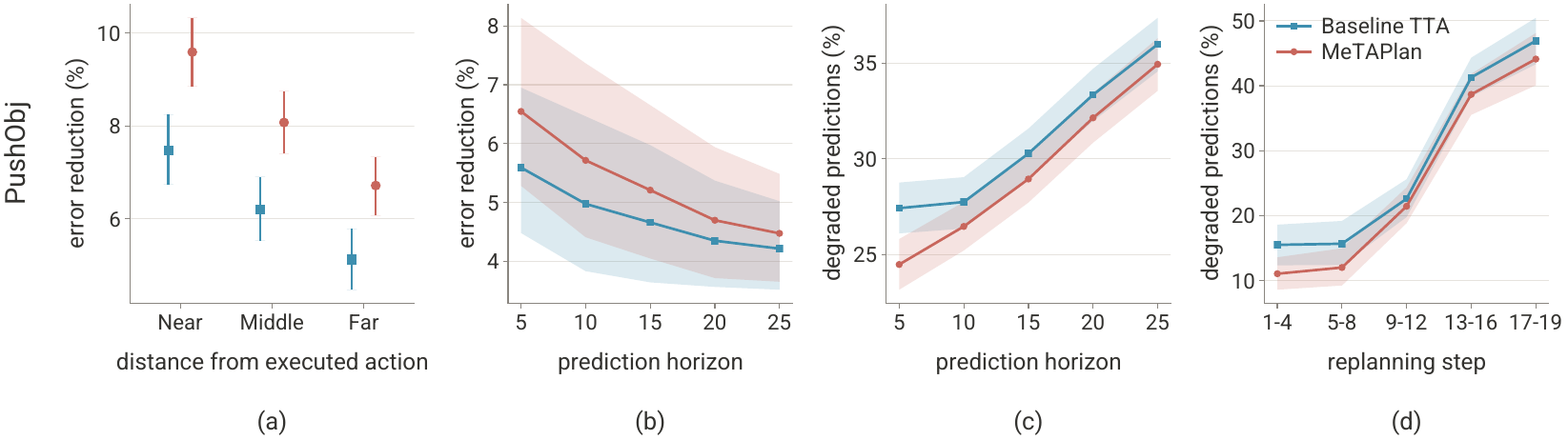}
    \caption{%
    \textbf{Effect of learned update scaling on candidate predictions with AdaJEPA on PushObj.}
    Predictor-only MeTAPlan and Baseline TTA are evaluated using the same records as Fig.~2 of the main paper.
    (a) Relative reduction in prediction error by action difference at five environment steps.
    (b) Relative reduction in prediction error across prediction horizons.
    (c) Fraction of degraded predictions across prediction horizons.
    (d) Fraction of candidate predictions degraded by each update across adaptation stages at a horizon of five environment steps.
    Baseline TTA corresponds to Cumulative in Fig.~2.
    Error bars and shading denote 95\% bootstrap confidence intervals over evaluation tasks.%
    }
    \label{fig:supp_learned_update_effect}
\end{figure*}

\subsection{Analysis with Encoder Updates}
\label{sec:supp_encoder_updates}

We further examine the effects of individual test-time updates when both the encoder and predictor are adapted.
Unlike the main analysis, which keeps the encoder fixed, we encode ground-truth future observations using the corresponding encoder before or after each update.
For DiverseMaze, we keep BatchNorm running statistics fixed during adaptation.

Figure~\ref{fig:supp_encoder_updates} shows the results for PushObj and DiverseMaze.
On PushObj, the relative reduction in prediction error decreases with larger action differences and longer prediction horizons, while the fraction of degraded predictions generally increases with prediction horizon.
Under Cumulative, the degraded fraction increases from $16.87\%$ at steps 5 to 8 to $48.54\%$ at steps 17 to 19, whereas it decreases under Reset.

On DiverseMaze, the relative reduction in prediction error also decreases with larger action differences and longer prediction horizons, while the fraction of degraded predictions increases with prediction horizon.
Under Cumulative, the degraded fraction increases from $12.77\%$ at steps 5 to 8 to $38.15\%$ at steps 17 to 19, whereas it remains below $7.5\%$ across all stages under Reset.

Because the encoder changes between evaluations, pre- and post-update prediction errors are measured in different latent representation spaces.
These results therefore do not isolate individual update effects in a shared latent representation space.

\subsection{Analysis with DINO-WM}
\label{sec:supp_dinowm}

We extend the analysis in Fig.~2 of the main paper to DINO-WM~\cite{zhou2025dinowm}, using three unseen object shapes in PushObj.
Following the main analysis, we keep the pretrained encoder fixed and evaluate the effects of individual predictor updates at the same planning states using the same candidate action sequences.

As shown in Fig.~\ref{fig:supp_dinowm_analysis}, the relative reduction in prediction error decreases from $5.51\%$ for Near candidates to $4.91\%$ for Far candidates.
Across prediction horizons of 5 to 25 environment steps, the relative reduction decreases from $6.58\%$ to $4.79\%$, while the fraction of degraded predictions increases from $23.86\%$ to $34.61\%$.
Under Cumulative, the fraction of candidate predictions degraded by each new update increases from $12.09\%$ at replanning steps 5 to 8 to $44.13\%$ at steps 17 to 19, whereas it remains close to zero under Reset.
These results show that the trends observed with AdaJEPA on PushObj also arise with DINO-WM.

\subsection{Individual Update Effects Across Sequential Adaptation}
\label{sec:supp_individual_updates}

Figure~2(d) of the main paper shows that later updates degrade more candidate predictions.
We examine whether these updates still reduce prediction error on average and how the adapted model compares with the pretrained model.

On PushObj, individual predictor updates reduce prediction error by $8.29\%$ at replanning steps 5 to 8 and $3.13\%$ at steps 17 to 19.
At the corresponding planning states, the adapted model reduces prediction error relative to the pretrained model by $27.87\%$ and $72.91\%$, respectively.

\subsection{Effect of Learned Update Scaling on Candidate Predictions}
\label{sec:supp_learned_update_effect}

We examine how learned update scaling affects the candidate predictions analyzed in Fig.~2 of the main paper.
To evaluate prediction changes in a fixed latent representation space, we meta-train a predictor-only version of MeTAPlan with the encoder fixed and compare it with predictor-only Baseline TTA.
We use the released AdaJEPA checkpoints for PushObj and DiverseMaze and the same frozen-model trajectories, planning states, and candidate action sequences as in Fig.~2 of the main paper.
For PushObj, the checkpoint differs from the world models evaluated in Table~1 of the main paper.
MeTAPlan results are averaged over three meta-training seeds, and 95\% bootstrap confidence intervals are computed at the task level.

Figure~\ref{fig:supp_learned_update_effect} shows that MeTAPlan increases the relative reduction in prediction error from 7.48\% to 9.59\% for Near candidates and from 5.12\% to 6.72\% for Far candidates.
It also lowers the fraction of degraded predictions from 25.44\% to 21.81\% for Near candidates and from 29.87\% to 26.99\% for Far candidates.
At a prediction horizon of 25 environment steps, the relative reduction increases from 4.21\% to 4.47\%, while the fraction of degraded predictions decreases from 35.98\% to 34.94\%.
On PushObj, these improvements extend across all evaluated action-difference groups and prediction horizons, although the dependence on both remains.

Across adaptation stages, MeTAPlan also lowers the fraction of degraded predictions, from 15.50\% to 11.05\% at replanning steps 1\textendash4 and from 46.92\% to 44.12\% at steps 17\textendash19.

We also evaluate the predictor-only models in closed-loop planning.
On unseen PushObj shapes, MeTAPlan achieves 46.0\% task success, compared with 44.1\% for predictor-only Baseline TTA.

On DiverseMaze, predictor-only MeTAPlan with $c=6$ increases the relative reduction in prediction error at five environment steps from $5.82\%$ to $8.46\%$, but yields smaller reductions across all action-difference groups.
The fraction of predictions degraded by each update increases from $2.94\%$ to $17.24\%$ at replanning steps 1 to 4 but decreases from $32.40\%$ to $18.58\%$ at steps 17 to 19.
In closed-loop planning on the test layouts, task success is $47.1\%$ with $c=6$ and $46.5\%$ with $c=32$, compared with $53.2\%$ for predictor-only Baseline TTA.

\begin{figure*}[t]
    \centering
    \includegraphics[width=0.95\textwidth]{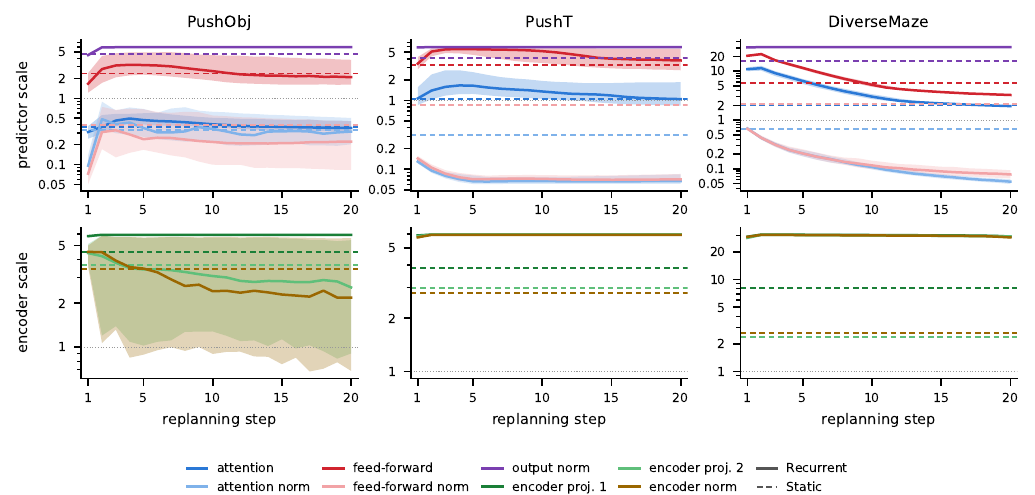}
    \caption{%
    \textbf{Learned scaling factors.}
    Scaling factors predicted by MeTAPlan (Recurrent) on the PushObj, PushT, and DiverseMaze test sets for predictor (top) and encoder (bottom) parameter groups.
    Solid lines show the median, and shaded regions indicate the 10th and 90th percentiles across planning states at each replanning step.
    These statistics are computed separately for each trained scaling model and then aggregated by taking the median across models.
    Dashed lines show the median constant scaling factors learned by Static across training runs.
    Dotted lines indicate a scaling factor of one.%
    }
    \label{fig:supp_learned_scales}
\end{figure*}

\subsection{Learned Scaling Factors}
\label{sec:supp_learned_scales}

Figure~\ref{fig:supp_learned_scales} shows how the scaling factors predicted by MeTAPlan (Recurrent) vary across replanning steps and planning states.
On PushObj, the feed-forward group exhibits substantial variation across planning states at the same replanning step.
On DiverseMaze, most predictor scaling factors decrease over replanning steps, with relatively little variation within each step.
These variations cannot be represented by the constant group-wise scaling factors of Static.

\section{Future Supervision and Update Scaling}

\subsection{Supervision Beyond the Executed Transition}
\label{sec:supp_future_supervision}

The future-supervision experiment in Sec.~4.4 of the main paper evaluates three unseen PushObj shapes (I, small tee, and square) across three evaluation seeds.
Relative to Baseline TTA, additional prediction losses for multi-step futures along the selected plan and for futures under unexecuted candidate actions at the shortest prediction horizon improve task success by $1.35$ and $0.62$ percentage points, respectively.
Combining these losses with multi-step prediction losses under unexecuted candidate actions yields a $2.42$-point improvement.
The reported gains are aggregated over all evaluation tasks across the three shapes.
All conditions use the released AdaJEPA PushObj checkpoint and follow Baseline TTA with one Adam update per replanning step, differing only in the additional prediction losses.
Multi-step losses are computed at horizons of 10, 15, 20, and 25 environment steps, with a weight of $\lambda=0.2$.
For candidate supervision, we randomly sample four candidate action sequences evaluated by CEM at the preceding planning state and obtain their ground-truth futures through simulator branching.
When included, candidate one-step losses are averaged with the executed-transition loss, while candidate multi-step losses use the same prediction horizons as the selected plan.

\subsection{Scaling Diagnostics}
\label{sec:supp_scaling_diagnostics}

For the offline PushObj analysis in Sec.~4.4 of the main paper, we keep the encoder fixed and select shared or group-wise scaling factors for five predictor parameter groups.
At each planning state, we select factors from $\{0, 0.25, 0.5, 1, 2, 4, 6\}$ by minimizing the mean prediction error over horizons of 5 to 25 environment steps.
We select the shared factor by exhaustive search and the group-wise factors by one pass of coordinate search initialized with the selected shared factor.
At five environment steps, the relative reduction in prediction error is $5.59\%$ without scaling, $3.58\%$ with a shared scale, and $7.86\%$ with group-wise scaling.
At 25 steps, the corresponding reductions are $4.21\%$, $12.42\%$, and $17.72\%$.

We also examine how the selected scaling factors vary across sequential adaptation.
For a scale shared across parameter groups, the median decreases from $1.0$ at replanning steps 1 to 4 to $0.5$ at steps 17 to 19.
The feed-forward group shows a larger change, from $6.0$ to $0.5$, while the output LayerNorm group decreases from $6.0$ to $1.0$.

The selected scales also vary across planning states within the same adaptation stage.
Even at steps 1 to 4, the selected shared scale is $0$ for $17\%$ of planning states and at least $4$ for $21\%$.
Selecting a shared scale based only on adaptation stage yields a relative reduction in prediction error of $0.67\%$ compared with the unscaled update (95\% CI: $[0.44, 1.17]\%$).
These results suggest that adaptation stage alone does not account for the variation in selected scaling factors.

\begin{table}[t]
\centering
\caption{%
\textbf{Closed-loop planning under in-distribution conditions with AdaJEPA.}
Task success rate (\%, mean $\pm$ std.) within 20 replanning steps.%
}
\label{tab:supp_id_results}
\small
\setlength{\tabcolsep}{3pt}
\begin{tabular}{lcc}
\toprule
Method
& PushObj ID $\uparrow$
& \shortstack{PushT\\(no corruption) $\uparrow$} \\
\midrule
Frozen
& $40.5$\,{\scriptsize$(\pm 2.1)$}
& $67.2$\,{\scriptsize$(\pm 6.7)$} \\
Reset
& $47.3$\,{\scriptsize$(\pm 3.0)$}
& $69.0$\,{\scriptsize$(\pm 8.0)$} \\
Baseline TTA
& $62.4$\,{\scriptsize$(\pm 3.2)$}
& $78.2$\,{\scriptsize$(\pm 5.7)$} \\
Baseline TTA (additional data)
& $62.9$\,{\scriptsize$(\pm 3.3)$}
& $76.1$\,{\scriptsize$(\pm 4.8)$} \\
\arrayrulecolor{black!35}
\midrule
\arrayrulecolor{black}
MeTAPlan (Static)
& $\mathbf{63.9}$\,{\scriptsize$(\pm 3.0)$}
& $78.7$\,{\scriptsize$(\pm 5.2)$} \\
MeTAPlan (Recurrent)
& $63.2$\,{\scriptsize$(\pm 3.0)$}
& $\mathbf{79.7}$\,{\scriptsize$(\pm 5.7)$} \\
\bottomrule
\end{tabular}
\end{table}

\begin{table*}[t]
\centering
\caption{%
\textbf{Closed-loop planning on individual unseen PushObj shapes.}
Task success rate (\%, mean $\pm$ std.) within 20 replanning steps across ten evaluation seeds.%
}
\label{tab:supp_pushobj_shapes}
\small
\setlength{\tabcolsep}{5pt}
\begin{tabular}{lccc}
\toprule
Method & I & Small tee & Square \\
\midrule
Baseline TTA
& $35.8$\,{\scriptsize$(\pm 5.5)$}
& $57.3$\,{\scriptsize$(\pm 6.8)$}
& $36.2$\,{\scriptsize$(\pm 5.6)$} \\
Baseline TTA (additional data)
& $33.7$\,{\scriptsize$(\pm 4.1)$}
& $52.7$\,{\scriptsize$(\pm 6.5)$}
& $36.7$\,{\scriptsize$(\pm 4.0)$} \\
\arrayrulecolor{black!35}
\midrule
\arrayrulecolor{black}
MeTAPlan (Static)
& $36.2$\,{\scriptsize$(\pm 5.3)$}
& $\mathbf{59.2}$\,{\scriptsize$(\pm 5.3)$}
& $36.5$\,{\scriptsize$(\pm 3.4)$} \\
MeTAPlan (Recurrent)
& $\mathbf{36.9}$\,{\scriptsize$(\pm 5.6)$}
& $58.6$\,{\scriptsize$(\pm 5.6)$}
& $\mathbf{37.2}$\,{\scriptsize$(\pm 4.0)$} \\
\bottomrule
\end{tabular}
\end{table*}

\begin{table*}[t]
\centering
\caption{%
\textbf{Closed-loop planning performance across visual shifts with AdaJEPA.}
Task success rate (\%) within 20 replanning steps, averaged over ten evaluation seeds.%
}
\label{tab:supp_visual_shifts}
\small
\setlength{\tabcolsep}{4pt}
\begin{tabular}{lccccccc}
\toprule
Method
& Gaussian blur
& Salt-and-pepper
& Dark
& Red Agent
& Red Block
& Red Anchor
& Average \\
\midrule
Frozen
& 52.0 & 56.8 & 70.0 & 55.2 & 14.2 & 32.2 & 46.7 \\
Reset
& 57.4 & 59.2 & 69.4 & 54.8 & 13.0 & 32.6 & 47.7 \\
Baseline TTA
& 70.8 & 70.0 & 79.2 & 68.2 & 9.8 & 36.8 & 55.8 \\
Baseline TTA (learned scalar)
& 74.4 & 71.6 & \textbf{81.6} & 69.6 & 12.2 & 39.0 & 58.1 \\
Baseline TTA (additional data)
& 69.3 & 70.3 & 74.3 & 72.0 & \textbf{16.1} & \textbf{39.1} & 56.8 \\
\arrayrulecolor{black!35}
\midrule
\arrayrulecolor{black}
MeTAPlan (Static)
& 76.4 & 73.3 & 79.5 & \textbf{72.5} & 10.3 & 33.9 & 57.6 \\
MeTAPlan (Recurrent)
& \textbf{77.8} & \textbf{74.5} & 79.1
& 70.6 & 12.5 & 38.1
& \textbf{58.8} \\
\bottomrule
\end{tabular}
\end{table*}

\begin{table*}[t]
\centering
\caption{%
\textbf{Closed-loop planning with different replanning step limits.}
Task success rate (\%, mean $\pm$ std.) on the test sets within 20, 30, and 40 replanning steps.
Standard deviations are computed across ten evaluation seeds for PushObj and ten groups of 50 tasks for DiverseMaze.%
}
\label{tab:supp_step_budget}
\small
\setlength{\tabcolsep}{4pt}
\begin{tabular}{lcccccc}
\toprule
& \multicolumn{3}{c}{PushObj Unseen Shapes}
& \multicolumn{3}{c}{DiverseMaze Unseen Layouts} \\
\cmidrule(lr){2-4}
\cmidrule(lr){5-7}
Method & 20 & 30 & 40 & 20 & 30 & 40 \\
\midrule
Baseline TTA
& $43.1$\,{\scriptsize$(\pm 4.1)$}
& $46.4$\,{\scriptsize$(\pm 4.0)$}
& $48.0$\,{\scriptsize$(\pm 4.3)$}
& $54.2$\,{\scriptsize$(\pm 6.9)$}
& $65.2$\,{\scriptsize$(\pm 4.2)$}
& $74.4$\,{\scriptsize$(\pm 5.3)$} \\
Baseline TTA (additional data)
& $41.0$\,{\scriptsize$(\pm 3.3)$}
& $43.3$\,{\scriptsize$(\pm 3.2)$}
& $44.5$\,{\scriptsize$(\pm 3.1)$}
& $58.0$\,{\scriptsize$(\pm 4.1)$}
& $68.2$\,{\scriptsize$(\pm 3.5)$}
& $73.9$\,{\scriptsize$(\pm 3.2)$} \\
\arrayrulecolor{black!35}
\midrule
\arrayrulecolor{black}
MeTAPlan (Static)
& $43.9$\,{\scriptsize$(\pm 2.8)$}
& $\mathbf{47.5}$\,{\scriptsize$(\pm 3.3)$}
& $\mathbf{49.0}$\,{\scriptsize$(\pm 3.5)$}
& $57.3$\,{\scriptsize$(\pm 4.9)$}
& $69.1$\,{\scriptsize$(\pm 5.2)$}
& $76.1$\,{\scriptsize$(\pm 4.3)$} \\
MeTAPlan (Recurrent)
& $\mathbf{44.2}$\,{\scriptsize$(\pm 3.0)$}
& $47.4$\,{\scriptsize$(\pm 3.0)$}
& $48.9$\,{\scriptsize$(\pm 3.1)$}
& $\mathbf{59.8}$\,{\scriptsize$(\pm 5.1)$}
& $\mathbf{70.9}$\,{\scriptsize$(\pm 3.6)$}
& $\mathbf{77.7}$\,{\scriptsize$(\pm 3.8)$} \\
\bottomrule
\end{tabular}
\end{table*}

\begin{table*}[t]
\centering
\caption{%
\textbf{Closed-loop planning performance under dynamics shifts on PointMaze-Medium.}
Task success rate (\%, mean $\pm$ std.) within 20 replanning steps.
Standard deviations are computed across ten evaluation seeds, after averaging over three meta-training seeds for MeTAPlan.%
}
\label{tab:supp_pointmaze}
\small
\setlength{\tabcolsep}{5pt}
\begin{tabular}{lcccc}
\toprule
Method & Default & Low mass & High damping & All \\
\midrule
Frozen
& $83.0$\,{\scriptsize$(\pm 4.0)$}
& $83.6$\,{\scriptsize$(\pm 3.4)$}
& $78.6$\,{\scriptsize$(\pm 4.4)$}
& $81.7$\,{\scriptsize$(\pm 3.0)$} \\
Reset
& $83.8$\,{\scriptsize$(\pm 4.7)$}
& $84.0$\,{\scriptsize$(\pm 5.9)$}
& $78.0$\,{\scriptsize$(\pm 3.8)$}
& $81.9$\,{\scriptsize$(\pm 3.9)$} \\
Baseline TTA
& $82.8$\,{\scriptsize$(\pm 5.1)$}
& $84.2$\,{\scriptsize$(\pm 5.0)$}
& $79.0$\,{\scriptsize$(\pm 5.2)$}
& $82.0$\,{\scriptsize$(\pm 4.0)$} \\
\arrayrulecolor{black!35}
\midrule
\arrayrulecolor{black}
MeTAPlan (Static)
& $\mathbf{84.0}$\,{\scriptsize$(\pm 4.4)$}
& $\mathbf{85.5}$\,{\scriptsize$(\pm 3.6)$}
& $\mathbf{79.5}$\,{\scriptsize$(\pm 3.8)$}
& $\mathbf{83.0}$\,{\scriptsize$(\pm 3.7)$} \\
MeTAPlan (Recurrent)
& $83.5$\,{\scriptsize$(\pm 4.3)$}
& $84.9$\,{\scriptsize$(\pm 3.7)$}
& $78.5$\,{\scriptsize$(\pm 3.6)$}
& $82.3$\,{\scriptsize$(\pm 3.3)$} \\
\bottomrule
\end{tabular}
\end{table*}

\begin{table*}[t]
\centering
\caption{%
\textbf{Sensitivity to the scaling bound.}
Task success rate (\%, mean $\pm$ std.) on the validation set within 20 replanning steps, across three meta-training seeds.
For PushObj, results are averaged over 1,050 tasks covering four training shapes and three unseen shapes using one pretrained world model.%
}
\label{tab:supp_scale_sensitivity}
\small
\setlength{\tabcolsep}{6pt}
\begin{tabular}{lccccc}
\toprule
Environment & $c=6$ & $c=16$ & $c=32$ & $c=48$ & Selected $c$ \\
\midrule
PushObj & $53.1 \pm 0.7$ & $52.5 \pm 2.3$ & $41.8 \pm 8.8$ & -- & $6$ \\
PushT (visual shifts) & $58.0 \pm 1.5$ & $58.7 \pm 2.2$ & $47.7 \pm 9.3$ & -- & $6$ \\
DiverseMaze & $57.6 \pm 1.7$ & $59.5 \pm 1.7$ & $60.7 \pm 1.2$ & $60.8 \pm 1.4$ & $32$ \\
PointMaze & $80.6 \pm 0.5$ & $81.3 \pm 0.3$ & $80.8 \pm 0.6$ & -- & $6$ \\
\bottomrule
\end{tabular}
\end{table*}

\begin{table*}[t]
\centering
\caption{%
\textbf{Effects of update decay on PushObj.}
Task success rate (\%, mean $\pm$ std.) within 20 replanning steps using one pretrained AdaJEPA world model.
Standard deviations are computed across ten evaluation seeds.
Differences from Baseline TTA are reported in percentage points, with paired 95\% confidence intervals in brackets.%
}
\label{tab:supp_update_decay}
\small
\setlength{\tabcolsep}{5pt}
\begin{tabular}{lcccc}
\toprule
Method & OOD $\uparrow$ & Difference & ID $\uparrow$ & Difference \\
\midrule
Baseline TTA
& $41.5 \pm 3.2$ & \textemdash
& $61.9 \pm 4.7$ & \textemdash \\
\midrule
Decay $\gamma=0.95$
& $38.8 \pm 3.8$ & $-2.7$\,{\scriptsize$[-4.8,-0.6]$}
& $59.2 \pm 4.0$ & $-2.7$\,{\scriptsize$[-4.7,-0.6]$} \\
Decay $\gamma=0.90$
& $37.2 \pm 3.8$ & $-4.3$\,{\scriptsize$[-5.8,-2.7]$}
& $54.0 \pm 3.3$ & $-7.9$\,{\scriptsize$[-9.5,-6.3]$} \\
Decay $\gamma=0.80$
& $32.7 \pm 3.3$ & $-8.8$\,{\scriptsize$[-10.7,-6.9]$}
& $47.1 \pm 3.8$ & $-14.8$\,{\scriptsize$[-16.3,-13.2]$} \\
\bottomrule
\end{tabular}
\end{table*}

\section{Meta-Training and Implementation Details}

For AdaJEPA, we follow the original test-time adaptation procedure and hyperparameters~\cite{wang2026adajepa}.
MeTAPlan scales the resulting updates without changing the baseline adaptation objective or optimizer settings.
For DINO-WM, we adapt only the predictor with a learning rate of $5\times10^{-4}$, keeping the DINOv2~\cite{oquab2024dinov} encoder fixed.

For AdaJEPA, we divide the predictor parameters into five groups: attention projections, LayerNorm preceding attention, the feed-forward network, and LayerNorm preceding the feed-forward network in the final Transformer block, together with the predictor output LayerNorm.
The three encoder groups correspond to the two Linear layers and LayerNorm in the encoder projection head.
For DINO-WM, we use the same five predictor groups.

For each parameter group, the scaling model uses the log root-mean-square of the update gradient, standardized using fixed statistics shared across environments, and the cosine similarity between the baseline update and the parameter displacement from the pretrained model.
The cosine similarity is set to zero at the first replanning step.
The eight-dimensional action summary contains the mean, standard deviation, and root mean square of actions in the adaptation buffer and the planner's mean action sequence, together with the standard deviations across final CEM candidates for the first action chunk and the entire sequence.
We apply $\tanh$ to the means and $\log(1+x)$ to the remaining statistics.
A linear projection adds these features to each group's input.
The recurrent scaling model uses a shared GRU with a hidden dimension of 16 and group embeddings of dimension 8.
Both Static and Recurrent are initialized with scaling factors of one.

Training episodes are generated by closed-loop planning on the separate meta-training tasks.
At each planning state, we sample $M=20$ candidate action sequences from the initial CEM proposal distribution.
We meta-train the scaling models using Adam with a learning rate of $0.01$ and gradient clipping at a norm of $1$, applying truncated backpropagation through time over $K=3$ consecutive replanning steps.
We train each scaling model for one epoch with batches of 32 episodes, using three meta-training seeds.
Each run uses 11,958 episodes for PushObj, 8,823 for PushT and DINO-WM, and 11,968 for DiverseMaze and PointMaze-Medium.

\section{Additional Experimental Results}

\subsection{Paired Confidence Intervals}
\label{sec:supp_paired_ci}

We compare MeTAPlan (Recurrent) with Baseline TTA on the same evaluation tasks.
PushObj and DINO-WM use ten evaluation seeds with 50 tasks per evaluated shape, while PushT uses ten seeds with 50 tasks for each of six visual shifts.
DiverseMaze uses ten groups of 50 tasks.
For each evaluation seed or task group, we compute task success rates within 20 replanning steps, averaging over pretrained world models and meta-training seeds where applicable, before taking the difference between methods.
We report the mean paired difference with a 95\% confidence interval based on the $t$-distribution.

On AdaJEPA, the differences are $+1.1$ percentage points (95\% CI: $[-0.4, 2.7]$) on PushObj unseen shapes, $+3.0$ ($[1.7, 4.2]$) on PushT visual shifts, and $+5.6$ ($[1.2, 10.1]$) on DiverseMaze unseen layouts.
On DINO-WM, the difference is $+0.5$ ($[-2.4, 3.5]$) on the unseen I shape.
The intervals exclude zero on PushT and DiverseMaze but span zero on PushObj and DINO-WM.
These intervals reflect variation across evaluation seeds or task groups after averaging over pretrained world models and meta-training seeds.

\subsection{In-Distribution Results}
\label{sec:supp_id}

Table~\ref{tab:supp_id_results} reports closed-loop task success under in-distribution conditions.
On PushObj, MeTAPlan (Static) and MeTAPlan (Recurrent) achieve success rates of $63.9\%$ and $63.2\%$, respectively, compared with $62.4\%$ for Baseline TTA and $62.9\%$ for the additional-data baseline.
On PushT without corruption, Recurrent achieves $79.7\%$, compared with $78.2\%$ for Baseline TTA.

\subsection{Results on Individual PushObj Shapes}
\label{sec:supp_pushobj_shapes}

Table~\ref{tab:supp_pushobj_shapes} reports task success on the three unseen PushObj shapes.
Both MeTAPlan variants outperform Baseline TTA on all three shapes.

\subsection{Results on Visual Shifts}
\label{sec:supp_visual_shifts}

Table~\ref{tab:supp_visual_shifts} reports closed-loop task success across six visual shifts with AdaJEPA.
MeTAPlan (Recurrent) achieves the highest average success rate of $58.8\%$, compared with $55.8\%$ for Baseline TTA.
Its largest gains occur under Gaussian blur and salt-and-pepper noise, while its performance on Dark is similar to Baseline TTA.
The additional-data baseline achieves the highest success rates on Red Block and Red Anchor.

\subsection{Results with Different Replanning Step Limits}
\label{sec:supp_step_budget}

Table~\ref{tab:supp_step_budget} reports task success under different replanning step limits.
Both MeTAPlan variants outperform Baseline TTA across all evaluated limits on PushObj and DiverseMaze.

\subsection{Results on Dynamics Shifts}
\label{sec:supp_pointmaze}

Following AdaJEPA~\cite{wang2026adajepa}, we evaluate PointMaze-Medium under default dynamics and two dynamics shifts: low mass ($\times 0.2$) and high damping ($\times 20$).
We use the released pretrained world model and evaluate 500 tasks per condition.
MeTAPlan is meta-trained under default dynamics.

Table~\ref{tab:supp_pointmaze} shows that Baseline TTA achieves $82.0\%$ task success, compared with $81.7\%$ for Frozen.
MeTAPlan (Static) and MeTAPlan (Recurrent) achieve slightly higher average success rates of $83.0\%$ and $82.3\%$, respectively.

\subsection{Additional Baselines and Ablations}
\label{sec:supp_additional_baselines}

\paragraph{Learned scalar baseline.}
For AdaJEPA, \emph{Baseline TTA (learned scalar)} learns a fixed scaling factor shared across parameter groups and replanning steps.
We optimize this factor on the same meta-training tasks as MeTAPlan using prediction errors on subsequently executed transitions, without ground-truth candidate futures.
The learned factors are $0.50$, $0.52$, and $0.61$ for the three PushObj world models, $1.48$ for PushT, and $1.13$ for DiverseMaze.

\paragraph{Additional-data baseline.}
\emph{Baseline TTA (additional data)} fine-tunes the pretrained world models using the corresponding training configurations and additional interaction data before applying Baseline TTA.
For PushObj, each of the three world models is fine-tuned with three seeds on the combined pretraining and additional trajectories.
For PushT and DINO-WM, fine-tuning uses uncorrupted T-shape trajectories, while DiverseMaze uses trajectories collected on the 40 meta-training layouts.
For PushObj and PushT, MeTAPlan constructs meta-training tasks from the start and goal states of segments extracted from the additional trajectories, whereas Baseline TTA (additional data) fine-tunes on all states of those trajectories.

\paragraph{Ablation variants.}
The ablations in Table~3 of the main paper use the PushObj and DiverseMaze validation sets.
PushObj uses one pretrained AdaJEPA world model, while DiverseMaze includes ten validation layouts (1,000 tasks).
The learned variants are evaluated across three meta-training seeds.
For Baseline TTA, PushObj results are averaged over three evaluation repetitions, while DiverseMaze is evaluated once.

On PushObj ID, Baseline TTA achieves 59.8\% success, compared with 55.2\% for Shared, 60.7\% for Executed-only, and 60.5\% for Recurrent.

\paragraph{Comparison with an MLP.}
We compare Recurrent with a two-layer MLP with 64 hidden units, using the same input features and meta-training objective but without recurrent hidden states.
On the PushObj, PushT, and DiverseMaze test sets, the MLP achieves task success rates of $44.1 \pm 3.0\%$, $57.5 \pm 3.4\%$, and $58.5 \pm 3.4\%$, respectively, compared with $44.2 \pm 3.0\%$, $58.8 \pm 3.4\%$, and $59.8 \pm 5.1\%$ for Recurrent.
The MLP outperforms Baseline TTA across all three settings and performs similarly to Recurrent.

\paragraph{Sensitivity to the scaling bound.}

Table~\ref{tab:supp_scale_sensitivity} reports the task success rates of MeTAPlan (Recurrent) on the validation set for different scaling bounds $c$.
We use $c=6$ as the default, consistent with the scaling range in the offline analysis of Sec.~4.4 of the main paper.
On PushObj and PushT, $c=32$ substantially reduces task success and increases variation across meta-training seeds.
Although $c=16$ slightly improves the mean success rate on PushT, the gain is small relative to the variation across seeds.
On DiverseMaze, task success improves substantially up to $c=32$, with little further improvement at $c=48$.
On PointMaze, all three bounds perform similarly.
We therefore use $c=6$ for PushObj, PushT, and PointMaze, and $c=32$ for DiverseMaze.

\paragraph{Update decay.}
Figure~2(d) of the main paper shows that each new update degrades a larger fraction of candidate predictions at later stages of cumulative adaptation.
We examine whether progressively reducing update magnitudes across replanning steps improves task success.
At replanning step $t$, we scale the baseline update of every adapted parameter group, including the encoder, by $\gamma^t$, where $t=0$ for the first update.
We evaluate $\gamma\in\{0.95,0.90,0.80\}$.

As shown in Table~\ref{tab:supp_update_decay}, all tested decay factors reduce task success under both OOD and ID conditions, with larger reductions for stronger decay.

\subsection{Computational Cost}
\label{sec:supp_computational_cost}

At test time, MeTAPlan uses the same planning and baseline adaptation procedures as Baseline TTA.
The additional computation consists of extracting scaling-model inputs, predicting scaling factors, and applying them to the baseline updates.
Neither Static nor Recurrent requires additional world-model updates or ground-truth candidate futures at test time.

On an NVIDIA RTX PRO 6000 GPU, the average planning and adaptation time per replanning step is $0.253$ s for Baseline TTA and $0.263$ s for MeTAPlan (Recurrent) on PushObj.
On DiverseMaze, the corresponding times are $0.272$ s and $0.283$ s.
These correspond to increases of $4.0\%$ and $4.1\%$, respectively.
Measurements are averaged over five sequential evaluation runs on one GPU.

\subsection{Qualitative Results}
\label{sec:supp_qualitative}

\begin{figure*}[t]
\centering
\includegraphics[width=\textwidth]{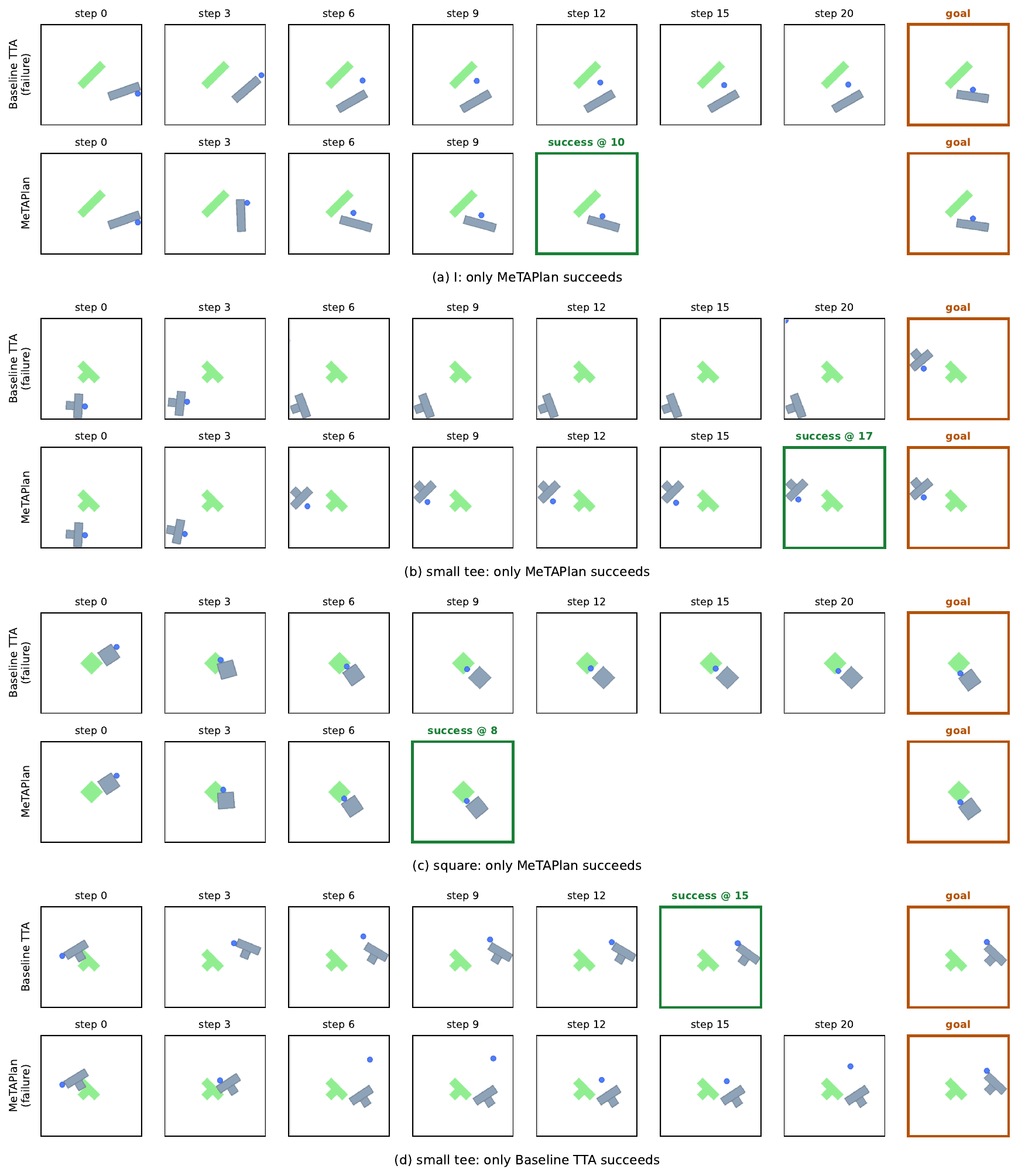}
\caption{%
\textbf{Qualitative examples on PushObj with unseen shapes.}
Each example shows Baseline TTA (top) and MeTAPlan (Recurrent) (bottom) on the same task.
Snapshots are shown at selected replanning steps until success or the 20-step limit.
A green frame marks success, and an orange frame marks the goal image.
The green region in the scene is an environment marker, not the goal.
Only MeTAPlan succeeds in examples (a) to (c), one for each unseen shape, while only Baseline TTA succeeds in (d).%
}
\label{fig:supp_qual_pushobj}
\end{figure*}

\begin{figure*}[t]
\centering
\includegraphics[width=\textwidth]{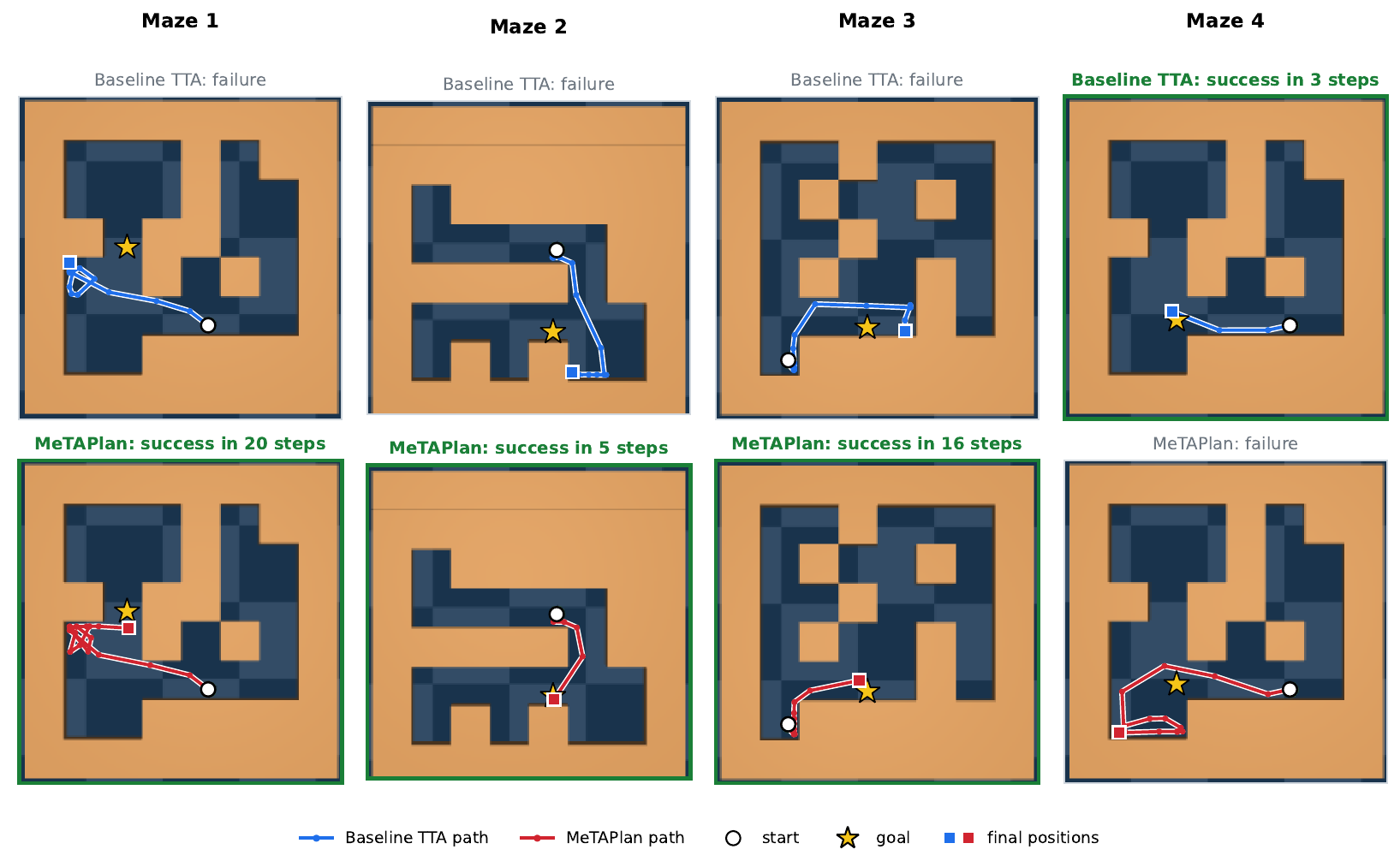}
\caption{%
\textbf{Qualitative examples on DiverseMaze with held-out layouts.}
Agent trajectories of Baseline TTA (top, blue) and MeTAPlan (Recurrent) (bottom, red) on the same tasks.
Dots mark replanning steps, circles the start, stars the goal, and squares the final positions of both methods.
Only MeTAPlan succeeds in Mazes~1 to 3, while only Baseline TTA succeeds in Maze~4.%
}
\label{fig:supp_qual_dm}
\end{figure*}

Figures~\ref{fig:supp_qual_pushobj} and~\ref{fig:supp_qual_dm} compare closed-loop trajectories of Baseline TTA and MeTAPlan (Recurrent) on the same test tasks.
We show examples where only MeTAPlan succeeds and examples where only Baseline TTA succeeds.

On DiverseMaze, Baseline TTA stops before reaching the goal (Maze~1), enters a dead end (Maze~2), or passes the goal (Maze~3), whereas MeTAPlan succeeds.
Maze~4 shows the opposite outcome.

\end{document}